\documentclass[11pt, logo, onecolumn, copyright]{minimax}
\usepackage[authoryear, sort&compress, round]{natbib}
\usepackage{styles/finbench}
\usepackage{amsmath,amsfonts,bm}

\def\eqref#1{equation~\ref{#1}}

\def\1{\bm{1}}

\DeclareMathAlphabet{\mathsfit}{\encodingdefault}{\sfdefault}{m}{sl}
\SetMathAlphabet{\mathsfit}{bold}{\encodingdefault}{\sfdefault}{bx}{n}

\title{Finance Last Exam: Can Frontier Agents Survive Senior Review on Practitioner-Built Financial Work?}

\reportnumber{}
\paperurl{}
\correspondingauthor{model@minimax.io}
\author{%
  Han~Wu\textsuperscript{1,*}, Lu~Zhang\textsuperscript{1,*}, Jihao~Gu\textsuperscript{1,*}, Xiaoxu~He\textsuperscript{1,*}, Yichen~Wang\textsuperscript{1,*}, Hanbo~Song\textsuperscript{1,*},
  Zheyou~Ai, Wayne~Cao, Lingxiao~Han, Yihua~Huo, Li~Jiang, Jiawei~Li, Keman~Li, Elliot~Liu, Gloria~Liu, Shucen~Liu, Zixun~Liu, Mingwei~Lyu, Zheng~Tan, Siyu~Wang, Beacon~Wu, Billy~Yang, Ivan~Yang, Jingyi~Yu, Jing~Zhang, Yinuo~Zhang, Guanghui~Zheng, Zoey~Zhou,
  Pengyu~Zhao\textsuperscript{1}, Yeyi~Yun\textsuperscript{1}\\
  {\Affilfont\textsuperscript{1}MiniMax \qquad \textsuperscript{*}Equal contribution}%
}
\hypersetup{pdftitle={Finance Last Exam Technical Report}, pdfauthor={MiniMax}}
\hypersetup{linkcolor=blue, urlcolor=blue, citecolor=blue}
\color{black}
\begin{abstract}
As frontier AI agents advance on financial QA and structured workbook tasks, maintaining benchmark headroom while staying grounded in real-world economic work remains a central challenge; we show that \emph{forward, first-principles construction}---faithfully reproducing core institutional assignments---naturally yields deeply unsaturated evaluations. We introduce \textbf{\benchname{}}, a benchmark of \textbf{28 long-horizon tasks} ($1{,}346$ atomic checks, including $89$ hard red-line gates) across five verticals---\textbf{PE \& Fundamental Research} (7), \textbf{Investment Banking} (3), \textbf{Asset Management \& Risk} (6), \textbf{Strategy Consulting \& Commercial Due Diligence} (6), and \textbf{Insurance \& Actuarial} (6)---spanning seven global and China markets. Co-created via value-chain decomposition and $\sim$40 \emph{Task--World--Rubric} interviews with senior practitioners from leading buy-side mega-funds, bulge-bracket banks, top-tier strategy consultancies, asset managers, and global insurers, each task pairs a terse \emph{Brief} dispatch with a \emph{Detailed} playbook over realistic offline data rooms (1--587 files), tagging checks across five capability dimensions and \emph{Mechanical} vs.\ \emph{Judgment} mode. Across eight frontier models graded by a blind three-family sandbox jury ($< 0.5$\,pp net bias; zero false kills across 3 gold packages / 14 gates), hard gates cut Brief scores by $19.8$--$24.8$ points ($49.8 \to 27.6$; $0/8 \ge 40/100$), Detailed playbooks add $+12.2$--$+23.8$ points, and full 28-task attribution exposes a $+10.5$\,pp Brief scissors gap separating \emph{Mechanical} ($59.3\%$) from \emph{Judgment} ($48.8\%$) execution. We welcome contributions and collaboration from financial practitioners to expand the benchmark to additional verticals and core workflows; project overview and live leaderboard: \url{https://financelastexam.ai/}.

\end{abstract}

\begin{document}
\maketitle
\fancyhead[C]{\footerfont Finance Last Exam Technical Report}
\setcounter{footnote}{0}

\par\vspace{0.55em}
\noindent\begin{minipage}{\textwidth}
  \centering
  \captionsetup{type=figure, font=small, skip=4pt}
  \includegraphics[width=0.98\textwidth]{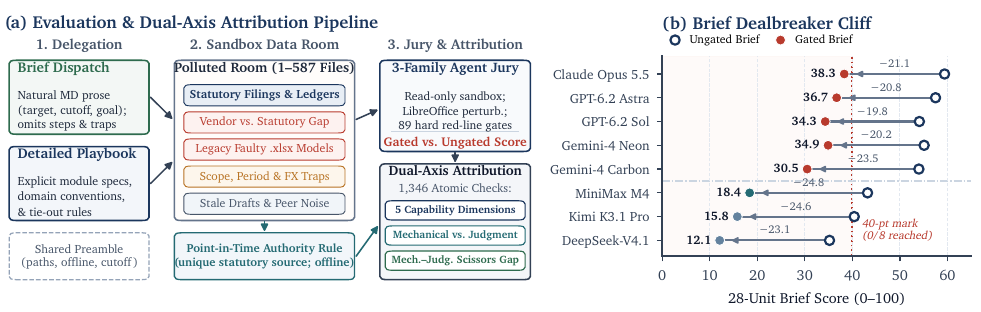}
  \captionof{figure}{\textbf{Architecture and headline Brief dealbreaker cliff of \benchname{}.} \textbf{(a)} Paired Brief vs.\ Detailed prompts run over realistic polluted data rooms (1--587 files); a read-only cross-family 3-judge jury verifies live formulas via LibreOffice perturbations, enforces 89 hard red-line gates (gated vs.\ ungated scoring, \S\ref{sec:scoring}), and attributes errors across five capability dimensions and \emph{Mechanical}/\emph{Judgment} modes. \textbf{(b)} Across all 28 units, hard gates cut Brief scores by $19.8$--$24.8$ points, leaving 0/8 models $\ge 40/100$.}
  \label{fig:framework}
\end{minipage}

\hypersetup{linkcolor=black, urlcolor=black, citecolor=black}
\makeatletter
\renewcommand*\l@subsection{\@dottedtocline{2}{1.5em}{2.3em}}
\renewcommand*\l@subsubsection{\@dottedtocline{3}{3.8em}{3.2em}}
\makeatother
\clearpage
\tableofcontents
\clearpage

\hypersetup{linkcolor=blue, urlcolor=blue, citecolor=blue}
\color{black}

\section{Introduction}\label{sec:intro}

Frontier AI agents can increasingly pass financial exams, answer filing-based queries, and populate clean modeling templates, yet a far more consequential question remains open: \emph{can they actually do the job?} As existing financial benchmarks approach saturation, maintaining evaluation headroom has often relied on a \emph{model-first} strategy---targeting observed model failure modes, layering synthetic edge cases or auxiliary constraints, or filtering items adversarially to keep scores low. While effective at preserving numerical difficulty, such approaches risk decoupling benchmark hardness from real economic value: strong performance on specialized stress tests does not necessarily indicate whether an agent can be trusted on a live desk. We advocate a complementary, \emph{forward} paradigm. Starting from first principles---faithfully reproducing the core, high-value assignments that senior practitioners execute over hours to days from terse dispatches inside messy data rooms under managing-director (MD) and investment-committee (IC) review---yields tasks that are \emph{intrinsically} hard and far from saturated without synthetic difficulty engineering. As a senior investment professional at a global buyout fund told us during our design interviews, current agents can already handle the mechanics of an intern---structuring tabs, replicating logic across worksheets, wiring scenario switches, and refreshing slides---but still cannot be trusted with an associate's judgment: decomposing business drivers from imperfect disclosures, resolving conflicting files, and defending a decision-ready base case. \textbf{\benchname{}} operationalizes this practical qualification bar: \emph{would the deliverable survive an MD's review?}\footnote{Unlike \emph{Humanity's Last Exam}, which targets frontier academic questions, or generalist computer-use suites such as \emph{Agents' Last Exam}~\cite{ale2026}, \benchname{} operationalizes a ``last exam'' as the practical senior-review qualification bar for delegating core institutional financial work; passing is a necessary---though not sufficient---condition for unsupervised deployment.}

Figure~\ref{fig:framework} summarizes our end-to-end evaluation pipeline, dual-axis attribution architecture, and headline 28-unit Brief dealbreaker cliff across eight frontier models. Concretely, consider a representative valuation and IC position-sizing task from our suite: rather than receiving an intern-level step-by-step manual (\emph{Detailed}), an analyst receives a natural supervisor dispatch of under 60 words (\emph{Brief}) that omits tacit sector mechanics---such as multi-year aged inventory capping future sales volume, channel price spreads governing margin upside, or ring-fencing captive finance-company interest and cash from core operations. The analyst works inside a 213-file shared sector drive mixing audited statutory reports, discrepant vendor exports, a predecessor's faulty workbook, and peer-company files---and after submitting the initial model, receives a follow-up email with three aggressive supervisor assumptions requiring an updated \texttt{v2} workbook and quantitative pushback before noon. Passing senior review requires getting the three-statement model, accounting and tax adjustments, and IC recommendation simultaneously right without a single dealbreaker error. The same institutional realism runs across the entire suite, from US take-private buyout underwriting and life-insurer RBC capital planning to UK annuity longevity studies, Canadian 376K-row commercial-auto ratemaking, European operational due diligence, HKEX scheme-of-arrangement voting analysis, and onshore fund liquidity risk control.

Measured against this MD-level standard, prior financial benchmarks capture valuable pieces but fall short along four structural dimensions (Table~\ref{tab:comparison}):
\begin{itemize}
  \item \textbf{Core-Workflow Depth vs.\ Model-First Difficulty:} Real institutional assignments couple financial modeling, technical accounting, tax or regulatory rules, and executive communication across coordinated multi-artifact deliverables (linked Excel models, Word memos, slide decks, and structured data tables) over hours to days---often with post-submission revisions as new facts or supervisor pushback arrive. Existing suites either terminate at text QA or research reports~\cite{finsearchcomp2025,fab2025,bigfinancebench2026,frontierfinance2026}, isolate single-workbook templates~\cite{bluefin2026,gaugev2_2026}, stay strictly single-turn~\cite{btb2026,dayjob2026}, or prioritize adversarial difficulty and peripheral constraints over core front- and middle-office workflows.
  \item \textbf{Cross-Vertical and Global-Plus-China Coverage:} Financial value creation spans advisory, dealmaking, portfolio management, and actuarial risk across heterogeneous accounting and regulatory regimes. Yet deliverable-level benchmarks cluster heavily in US investment banking~\cite{btb2026,atlas2026}, leaving strategy consulting and commercial due diligence, buy-side portfolio risk management, and insurance/actuarial science---as well as comprehensive cross-market coverage spanning both global jurisdictions (US GAAP/SEC, IFRS/EU, NAIC, BMA, Canadian actuarial standards) and China (CAS, HK Takeovers Code, onshore fund covenants)---largely unmeasured within a single suite.
  \item \textbf{Realism of Delegation and Contaminated Data Rooms:} Senior practitioners delegate via terse briefs into messy folders containing superseded drafts, vendor exports that disagree with filed statements, definition shifts across periods or accounting standards, and faulty legacy workbooks. Existing benchmarks either hand models exhaustive step-by-step specifications or stage clean inputs~\cite{btb2026,gaugev2_2026}; even where noisy files appear~\cite{atlas2026,dayjob2026,pebench2026}, multi-source accounting, version, and basis conflicts are rarely enforced through explicit dealbreaker gates tied to unique authoritative filings.
  \item \textbf{MD-Standard Scoring, Attribution, and Unbiased Verification:} Institutional review tolerates defensible intervals on forward-looking assumptions while imposing zero-tolerance rejection on fatal errors (unbalanced statements, cash plugs, hardcoded formulas, post-cutoff leakage, or statutory breaches). Existing multi-file suites either aggregate static rubrics linearly (e.g., PE Bench, \citealp{pebench2026}, and the initial BankerToolBench v1.0 rubric, \citealp{btb2026}), letting surface formatting mask dealbreakers, or enforce undifferentiated all-pass rules~\cite{dayjob2026} that conflate minor style preferences with business red lines; moreover, aggregate scores rarely separate deterministic mechanical execution from open-ended institutional judgment (\emph{Financial Sense}), and single-vendor evaluators remain vulnerable to co-family self-preference~\cite{pombal2026}.
\end{itemize}

To address all four gaps through forward, practitioner-driven engineering, we built \benchname{} from the value chain upward (\S\ref{sec:benchmark}):
\begin{itemize}
  \item \textbf{First-Principles Domain Decomposition:} We first decomposed financial services into \textbf{13 sectors, 42 sub-industries, and 90 atomic capabilities}, then prioritized the \textbf{five high-value verticals} where analytical work carries the greatest institutional leverage---\textbf{PE \& Fundamental Research} (7 tasks), \textbf{Investment Banking} (IBD, 3), \textbf{Asset Management \& Risk} (AM \& Risk, 6), \textbf{Strategy Consulting \& Commercial Due Diligence} (Consulting \& CDD, 6), and \textbf{Insurance \& Actuarial} (Insurance, 6)---synthesizing \textbf{28 end-to-end tasks} spanning seven global and China markets (US, UK, Europe/Netherlands, Canada, Bermuda, Hong Kong, and Mainland China), including multi-artifact deliverables and multi-round evolving assignments.
  \item \textbf{Structured Practitioner Co-Creation Pipeline:} Rather than crowdsourcing prompts, we partnered with practicing senior professionals from leading buy-side mega-funds, bulge-bracket banks, top-tier strategy consultancies, leading hedge funds and asset managers, and global insurers and reinsurers. Every task began with a structured \emph{Task--World--Rubric} interview defining the core desk workflow, realistic workspace defects, and senior-review rejection criteria, then iterated through a closed-loop pipeline: forensic intake and leakage scrubbing (SHA-256 inventories, hidden-sheet/comment/metadata/timestamp sanitization, desensitization or schema-matched synthesis, and requirement-to-source mapping), multi-model pilot rollouts returned anonymously to the authoring expert for iterative sign-off, and strict \emph{4-item} (correctness, capability classification, offline solvability, declarative gradability) $\times$ \emph{3-suite} (non-redundancy, non-conflict, gate calibration) freeze gates.
  \item \textbf{Intrinsic Difficulty and Endogenous Realism:} Difficulty arises directly from authentic work rather than synthetic difficulty engineering. Workspaces run strictly offline with enforced point-in-time cutoffs and contain 1 to 587 heterogeneous files preserving five real conflict classes (superseded versions, vendor-vs.-statutory discrepancies, accounting/period basis traps, broken legacy workbooks, and peer distractors), plus supervisor emails testing pushback against flawed priors and hindsight bias. Each task pairs a natural \emph{Brief} dispatch with an expanded \emph{Detailed} playbook over the identical workspace, annotated across five institutional capability dimensions (\emph{Delivery \& Presentation}, \emph{Data Grounding}, \emph{Quantitative Accuracy}, \emph{Auditability \& Consistency}, and \emph{Professional Judgment}) and \emph{Mechanical} vs.\ \emph{Judgment} verification modes to support fine-grained attribution of capability bottlenecks, judgment gaps, and data-room contamination failures.
  \item \textbf{Senior-Review Rubrics and Validated Cross-Family Judging:} Across the 28 tasks, practitioners authored \textbf{1,346 checkable binary rubric items} (no partial credit, weighted $1/3/5$ by materiality, including \textbf{89 hard red-line gates}), expert-calibrated defensible intervals for judgmental inputs, and headless LibreOffice/Python dynamic formula perturbations. Every deliverable is graded inside a read-only sandbox---where claims in chat never count as evidence---by a blind three-family agentic jury (one Anthropic, one OpenAI, and one Google judge) applying \texttt{per\_judge} dealbreaker gating prior to averaging (\S\ref{sec:judge}).
\end{itemize}

Evaluating eight frontier models across all 28 tasks under standardized offline containerized setups (\S\ref{sec:setup}--\S\ref{sec:judge}) surfaces four headline findings:
\begin{enumerate}
  \item \textbf{Core Realistic Work Remains Deeply Unsaturated Under MD Red Lines:} On ungated partial credit ($\mathcal{S}^-$), frontier models average $49.8/100$ on terse Brief dispatches (proprietary flagships $54.0$--$59.4$). Enforcing our 89 senior-review hard gates plunges Brief scores by \textbf{$19.8$ to $24.8$ points} across every model (8-model mean drops to \textbf{$27.6$}), leaving \textbf{zero models at or above $40/100$ overall} (Claude Opus~5.5 leads at $38.3$). On high-stakes buy-side tasks, all eight models score $0.0$ on Gated Brief for intraday RMB 100M redemption execution and all five proprietary flagships score $0.0$ on semiconductor memory-cycle exposure sizing ($2.2$ eight-model mean).
  \item \textbf{Professional Judgment and the $+10.5$\,pp Mechanical--Judgment Scissors Gap Are the Shared Frontier Bottleneck:} Providing Detailed playbooks triggers a universal \textbf{$+12.2$ to $+23.8$ point gated jump} across all eight models (lifting the 8-model gated mean from $27.6$ to $45.7$, $+18.0$ points). Full 28-task item-level attribution reveals a universal \textbf{$+10.5$\,pp Brief scissors gap ($\GammaMJ$)} between deterministic \emph{Mechanical} checks ($59.3\%$) and open-ended \emph{Judgment} checks ($48.8\%$)—with \emph{Professional Judgment} ($48.4\%$ Brief $\to$ $60.8\%$ Detailed) and \emph{Quantitative Accuracy} ($52.8\% \to 69.2\%$) forming the universal frontier bottlenecks, while \emph{Auditability \& Consistency} separates proprietary flagships ($75.0\%$) from open-weight models ($51.8\%$).
  \item \textbf{Sharp Cross-Vertical Specialization and Recurring Failure Mechanisms:} Task-clustered bootstrap confidence intervals show that the top four proprietary flagships form a statistically overlapping frontier tier ($44.3$--$50.2$ overall) with sharp cross-vertical specialization: \textbf{four different models lead at least one vertical} on point estimates (Claude Opus~5.5 leads Consulting \& CDD at $59.5$ and Insurance at $59.3$; GPT-6.2 Sol leads PE \& Fundamental Research at $50.3$; GPT-6.2 Astra leads AM \& Risk at $43.5$; Gemini-4 Neon leads the 3-unit IBD suite at $66.9$). Within the open-weight/PRC tier, MiniMax~M4 leads all three 28-unit gated aggregates ($28.9$ overall, significantly above Kimi K3.1 Pro at $23.8$) and four of five verticals (surpassing both GPT-6.2 variants on gated IBD). Across all 89 hard gates, failures cluster in five actionable mechanisms—formula engineering, balance-sheet/valuation bridges, regulatory/blinding red lines, multi-source authority inversion, and multi-turn state propagation—while our telemetry reveals a $10\times$ compute spread across models.
  \item \textbf{Empirical Validation of Cross-Family Sandbox Judging:} Across $n=84$ actuarial cells, each individual judge family exhibits a $+1.00$ to $+2.02$\,pp self-preference bonus toward its own model family; our balanced three-family jury cancels these offsets to $< 0.5$\,pp ($\le 0.41$\,pp for the primary jury), while blind grading of three full practitioner gold reference packages in Consulting \& CDD achieves $97.0$--$100.0$ with \textbf{zero false-positive gate rejections across all 14 native gates}.
\end{enumerate}

Our contributions are fourfold:
\begin{enumerate}
  \item \textbf{A Forward, First-Principles Benchmark Engineering Methodology:} A systematic pipeline combining financial value-chain decomposition (13 sectors / 42 sub-industries / 90 capabilities), structured \emph{Task--World--Rubric} practitioner interviews, forensic anti-leakage intake, iterative multi-model expert calibration, and $4 \times 3$ freeze gates---showing that faithful reproduction of core institutional work naturally preserves benchmark headroom and high diagnostic power without synthetic difficulty engineering.
  \item \textbf{The \benchname{} Suite Across Five Verticals and Global-Plus-China Markets:} 28 practitioner-authored, long-horizon deliverable tasks (1--587 workspace files, multi-artifact packages, and multi-round workflows) spanning PE \& Fundamental Research, Investment Banking (IBD), Asset Management \& Risk (AM \& Risk), Strategy Consulting \& Commercial Due Diligence (Consulting \& CDD), and Insurance \& Actuarial (Insurance) across seven international and Chinese jurisdictions.
  \item \textbf{MD-Standard Hard-Gated Scoring and Validated Cross-Family Agentic Jury:} 1,346 binary checks (weighted $1/3/5$ on positive items, including 89 \texttt{per\_judge} hard red-line gates), defensible assumption intervals, and headless LibreOffice formula perturbations, evaluated by a read-only three-family sandbox jury empirically proven to neutralize self-preference bias with zero gold-reference false rejections.
  \item \textbf{Diagnostic Protocol and Empirical Anatomy of Frontier Failures:} Paired Brief-vs.-Detailed prompts coupled with 100\% dual-axis classification (five institutional capability dimensions $\times$ \emph{Mechanical} vs.\ \emph{Judgment}) and native data-room contamination gates, paired with full eight-model evaluations quantifying the dealbreaker cliff, the Mechanical--Judgment scissors gap, multi-turn degradation, cross-vertical rank inversions, and the compute--latency Pareto frontier.
\end{enumerate}

\begin{table}[t]
  \centering
  \scriptsize
  \begin{threeparttable}
    \caption{Comparison of \benchname{} with representative financial benchmarks. Symbols: \cmark{} supported; \pmark{} partial; \xmark{} unsupported.}
    \label{tab:comparison}
    \setlength{\tabcolsep}{1.5pt}
    \renewcommand{\arraystretch}{1.12}
    \begin{tabular*}{\textwidth}{@{\extracolsep{\fill}}lcccccccc@{}}
      \toprule
      \textbf{Benchmark} &
      \makecell[bc]{\textbf{Real-File}\\\textbf{Deliverables}} &
      \makecell[bc]{\textbf{Long-}\\\textbf{Horizon}\\\textbf{Work}} &
      \makecell[bc]{\textbf{Messy}\\\textbf{Multi-File}\\\textbf{Workspace}} &
      \makecell[bc]{\textbf{Seeded}\\\textbf{Conflicts \&}\\\textbf{Stale Files}} &
      \makecell[bc]{\textbf{Multiple}\\\textbf{Finance}\\\textbf{Verticals}} &
      \makecell[bc]{\textbf{Global \&}\\\textbf{China}\\\textbf{Coverage}} &
      \makecell[bc]{\textbf{Paired}\\\textbf{Briefs \&}\\\textbf{Attribution}} &
      \makecell[bc]{\textbf{Hard-Gated}\\\textbf{Scoring}} \\
      \midrule
      FinSearchComp~\citeyearpar{finsearchcomp2025}      & \xmark & \xmark & \xmark & \xmark & \xmark & \cmark & \xmark & \xmark \\
      Finance Agent v2.1~\citeyearpar{fab2025}           & \xmark & \xmark & \xmark & \xmark & \xmark & \xmark & \xmark & \cmark \\
      FrontierFinance (Samaya)~\citeyearpar{frontierfinance2026} & \xmark & \xmark & \xmark & \xmark & \xmark & \xmark & \xmark & \pmark \\
      BlueFin~\citeyearpar{bluefin2026}                  & \cmark & \pmark & \pmark & \xmark & \pmark & \xmark & \xmark & \pmark \\
      GAUGE~\citeyearpar{gaugev2_2026}                   & \cmark & \cmark & \pmark & \xmark & \xmark & \xmark & \xmark & \cmark \\
      BankerToolBench~\citeyearpar{btb2026}              & \cmark & \cmark & \cmark & \xmark & \xmark & \xmark & \pmark & \cmark \\
      ATLAS-Finance~\citeyearpar{atlas2026}              & \cmark & \cmark & \cmark & \cmark & \xmark & \xmark & \xmark & \cmark \\
      DAYJOB-Finance~\citeyearpar{dayjob2026}            & \cmark & \cmark & \cmark & \cmark & \cmark & \xmark & \xmark & \xmark \\
      \midrule
      \textbf{\benchname{}}                              & \cmark & \cmark & \cmark & \cmark & \cmark & \cmark & \cmark & \cmark \\
      \bottomrule
    \end{tabular*}
    \begin{tablenotes}[flushleft]
      \scriptsize
      \item \textit{Notes:} \emph{FrontierFinance (Samaya)} denotes the 220-query text/JSON deep-research suite~\cite{frontierfinance2026}, distinct from the homonymous 25-task financial modeling suite of \citet{frontierfinance_kensho2026} (\S\ref{sec:related}); \emph{Finance Agent v2.1} and \emph{BankerToolBench} reflect their updated gated scoring protocols (extending \citealp{fab2025} and the initial \citealp{btb2026} v1.0 rubric, respectively). Under \emph{Messy Multi-File Workspace}, \pmark{} denotes single-workbook or fixed-template inputs; under \emph{Seeded Conflicts \& Stale Files}, \benchname{} enforces unique authoritative source priority directly via native \emph{Data Grounding} dealbreaker gates (\S\ref{subsec:workspace}); under \emph{Paired Briefs \& Attribution}, \pmark{} denotes coarse prompt-context ablations without item-level five-capability and verification-mode (\emph{Mechanical} vs.\ \emph{Judgment}) attribution; under \emph{Hard-Gated Scoring}, DAYJOB-Finance is marked \xmark{} because it uses equal-weight all-pass grading without distinct hard red-line gates, while \pmark{} denotes soft weighting or partial gating. Cross-occupation and additional industry suites (FrontierFinance-Kensho/MIT~\citeyearpar{frontierfinance_kensho2026}, GDPval, APEX-Agents, BigFinanceBench, PE Bench) are discussed in \S\ref{sec:related}.
    \end{tablenotes}
  \end{threeparttable}
\end{table}

\section{Related Work}\label{sec:related}

\paragraph{Financial QA and Deep Research.}
Early financial benchmarks centered on fact extraction and short-horizon reasoning, exemplified by numerical calculation over report snippets in FinQA~\cite{finqa2021} and open-book question answering over full regulatory filings in FinanceBench~\cite{financebench2023}. As search and code-execution tools entered agent architectures, evaluation shifted toward multi-step, open-ended investment research workflows. Finance Agent Benchmark~\cite{fab2025}, BigFinanceBench~\cite{bigfinancebench2026}, and Samaya AI's FrontierFinance~\cite{frontierfinance2026} design open-ended research queries grounded in US and global public disclosures to test autonomous retrieval and long-form prose synthesis across multiple sources, whereas BizFinBench.v2~\cite{bizfinbench2026} and FinSearchComp~\cite{finsearchcomp2025} extend evaluation to Chinese capital markets, with FinSearchComp showing that Greater China's localized information ecosystem and market environment widen the accuracy gap between frontier models and human experts relative to global markets. These benchmarks all terminate at conversational answers or text reports, keeping evaluation focused on information retrieval and prose synthesis rather than the editable files required in financial practice.

\paragraph{Financial Modeling and Workspace Deliverables.}
Targeting editable financial artifacts, SpreadsheetBench 2~\cite{spreadsheetbench2_2026}, MBABench-2.0~\cite{mbabench2026}, and Kensho's homonymous FrontierFinance modeling benchmark~\cite{frontierfinance_kensho2026} (25 long-horizon computer-use financial modeling tasks paired with detailed rubrics and human baselines) evaluate multi-sheet statement projections, transaction analyses, and formula debugging inside native \texttt{.xlsx} workbooks, advancing financial benchmarks from static prose to structured modeling. Building on this shift, recent benchmarks move into multi-file workspace deliverables over extended horizons. Cross-occupation suites such as GDPval~\cite{gdpval2025}, APEX-Agents~\cite{apex2026}, and Agents' Last Exam~\cite{ale2026}---alongside adjacent legal benchmarks~\cite{harveylab2026,legalresearchbench2026}---span general office and commercial service workflows, prioritizing cross-industry or non-financial breadth over systematic depth across financial functions and regional regulatory regimes. Within finance, BankerToolBench~\cite{btb2026} and ATLAS-Finance~\cite{atlas2026} examine sell-side investment banking workflows requiring agents to synthesize deal documents into financial models, memos, and slide decks, with the latter introducing dynamic mid-execution requirement updates, while DAYJOB-Finance~\cite{dayjob2026} and PE Bench~\cite{pebench2026} cover concise colleague dispatches across corporate finance and credit as well as buyout due-diligence data rooms. Compared with these Western-market and single-track suites, \benchname{} unifies strategy consulting and commercial due diligence, investment banking, PE and fundamental research, asset management and risk, and insurance and actuarial workflows within a single benchmark, incorporates multi-round evolving assignments, and covers Greater China and global institutional regimes spanning Chinese Accounting Standards and onshore or Hong Kong securities regulation.

\paragraph{Deliverable Grading and Failure Attribution.}
Open-ended financial deliverables span multiple linked files and require professional trade-offs under imperfect information, placing strict demands on both grading reliability and failure attribution. In rubric design, institutional review permits forward-looking valuation assumptions to fall within defensible ranges while enforcing zero-tolerance rejection on fatal errors such as unbalanced statements, hardcoded formulas, or regulatory breaches. Although BlueFin~\cite{bluefin2026} and GAUGE~\cite{gaugev2_2026} respectively introduce upstream driver perturbations and empirical analyst intervals for single-workbook models, existing multi-file benchmarks either aggregate static rubric items linearly (such as PE Bench, \citealp{pebench2026}, and the initial BankerToolBench v1.0 rubric, \citealp{btb2026}, prior to v1.1 critical-criterion gating), allowing routine formatting credit to mask fatal dealbreakers, or enforce undifferentiated all-pass rules~\cite{dayjob2026,harveylab2026} that conflate minor layout preferences with core red lines. In failure attribution, long-horizon suites that compare brief and detailed instructions~\cite{gdpval2025,btb2026} track only aggregate score shifts without separating deterministic mechanical execution from open-ended analytical judgment, while suites staging conflicting data-room files~\cite{atlas2026,dayjob2026,pebench2026} rarely audit source-priority compliance through explicit dealbreaker gates tied to unique authoritative filings. \benchname{} bridges these gaps by combining a dual-track rubric integrating red-line gates, dynamic recalculation, and tolerance intervals with paired prompts, dual-axis capability attribution (five institutional capability dimensions $\times$ \emph{Mechanical} vs.\ \emph{Judgment}), and direct data-room contamination gate audits, measuring the true gap between current agents and autonomous financial practice.

\section{Benchmark Design, Co-Creation, and Scoring}\label{sec:benchmark}

This section describes how \benchname{} was designed and built: the taxonomy audit and practitioner interviews that motivated its structure (\S\ref{subsec:motivation}), the 28-task suite together with its paired-prompt and polluted-workspace specifications (\S\ref{subsec:overview}), our closed-loop expert co-creation and quality-control pipeline (\S\ref{sec:construction}), and the dual-axis rubric schema and dual-track scoring protocol (\S\ref{sec:scoring}).

\subsection{Design Motivation: Taxonomy Mapping and Practitioner Interviews}\label{subsec:motivation}

\begin{table}[t]
  \centering
  \scriptsize
  \begin{threeparttable}
    \caption{From taxonomy mapping and structured \emph{Task--World--Rubric} practitioner interviews to \benchname{}'s design.}
    \label{tab:motivation}
    \setlength{\tabcolsep}{4pt}
    \renewcommand{\arraystretch}{1.10}
    \begin{tabularx}{\textwidth}{@{}>{\raggedright\arraybackslash}p{3.25cm} >{\raggedright\arraybackslash}X >{\raggedright\arraybackslash}p{4.65cm}@{}}
      \toprule
      \textbf{Design Dimension} & \textbf{Practitioner \& Taxonomy Finding} & \textbf{Resulting \benchname{} Choice} \\
      \midrule
      \textbf{1.\ Scope \& Depth}\newline (\emph{Cross-functional, multi-market workflows}) &
      Mapping existing suites onto institutional workflows shows file-deliverable benchmarks cluster in single-market banking or single clean workbooks, while Greater China suites stop at QA. Real half-day to multi-day assignments typically span modeling, accounting/tax, and decision memos together. &
      Curate \textbf{28 end-to-end tasks across five verticals} (PE \& Fundamental Research, Investment Banking, Asset Management \& Risk, Strategy Consulting \& Commercial Due Diligence, and Insurance \& Actuarial; seven global and China markets), including multi-artifact and multi-turn workflows. \\
      \addlinespace[2.5pt]
      \textbf{2.\ Delegation Realism}\newline (\emph{Structure works; tacit judgment fails}) &
      Practitioners report frontier models already handle structural mechanics (3-statement shells, tab replication, scenario switches), but fail on unstated sector drivers (e.g., hospital bed $\times$ utilization ramps, 5-year aged-inventory capacity caps, CAS tax/cash adjustments). &
      \textbf{Paired Brief (natural supervisor dispatch) vs.\ Detailed (intern playbook) prompts} graded under a dual-axis rubric (five institutional capability dimensions $\times$ \emph{Mechanical} vs.\ \emph{Judgment} verification mode) to separate deterministic mechanics from open-ended institutional judgment. \\
      \addlinespace[2.5pt]
      \textbf{3.\ Data-Room Reality}\newline (\emph{Workspace ``pollution'' is a primary failure}) &
      Interviewees identify messy folders as a primary source of live failures: mixing superseded and final versions, blending management, broker, and statutory figures (e.g., partial-year consolidation, pre/post-IFRS 16 shifts), inconsistent line-item labels, and faulty legacy models. &
      \textbf{Heterogeneous workspaces (up to 587 files)} embedding five real conflict classes, each resolvable by a unique authoritative filing and enforced via native \emph{Data Grounding} dealbreaker gates. \\
      \addlinespace[2.5pt]
      \textbf{4.\ Senior-Review Bar}\newline (\emph{Defensible ranges vs.\ fatal dealbreakers}) &
      Raw data granularity admits multiple valid driver splits and assumption intervals, yet cash-plug balancing, LTM/FY exit mismatches, pasted constants, or hindsight-biased trade reviews trigger immediate rejection. &
      \textbf{Two-tier rubrics} (dealbreaker gates + $1/3/5$-weighted discriminative items) + \textbf{defensible intervals} + \textbf{dynamic LibreOffice driver perturbations}. \\
      \bottomrule
    \end{tabularx}
  \end{threeparttable}
\end{table}

Most financial benchmarks start from convenient public artifacts—single-filing QA pairs or standalone spreadsheet templates—rather than how institutional teams delegate, execute, and review work. Before authoring tasks, we conducted a two-stage design study summarized in Table~\ref{tab:motivation}.

First, mapping prior benchmarks onto our domain taxonomy (13 sectors, 42 sub-industries, and 90 atomic capabilities) highlighted two gaps: deliverable-level benchmarks concentrate on US investment-banking templates or single clean workbooks, while Chinese benchmarks remain limited to retrieval QA; meanwhile, real half-day to multi-day assignments rarely sit inside a single narrow skill, coupling financial modeling with technical accounting, tax rules, debt or fund covenants, and executive recommendations. Second, we conducted structured \emph{Task--World--Rubric} interviews with approximately 40 practicing vice presidents, senior associates, portfolio managers, IPO sponsors, management consultants, and actuaries across buyout mega-funds, bulge-bracket and PRC investment banks, asset managers, strategy consultancies, and insurers. Three operational lessons directly shaped \benchname{}: (1) frontier agents already replicate explicit templates reliably, so evaluation must test unprompted domain scoping and judgment (\emph{Brief} vs.\ \emph{Detailed}); (2) dirty shared drives—conflicting vendor exports, superseded drafts, and faulty legacy workbooks—cause a large share of live errors; and (3) senior review combines defensible ranges on forward-looking assumptions with zero tolerance on fatal accounting, formula, or compliance failures.

\subsection{Task Suite, Paired Prompts, and Polluted Workspaces}\label{subsec:overview}

\begin{figure}[t]
  \centering
  \includegraphics[width=\textwidth]{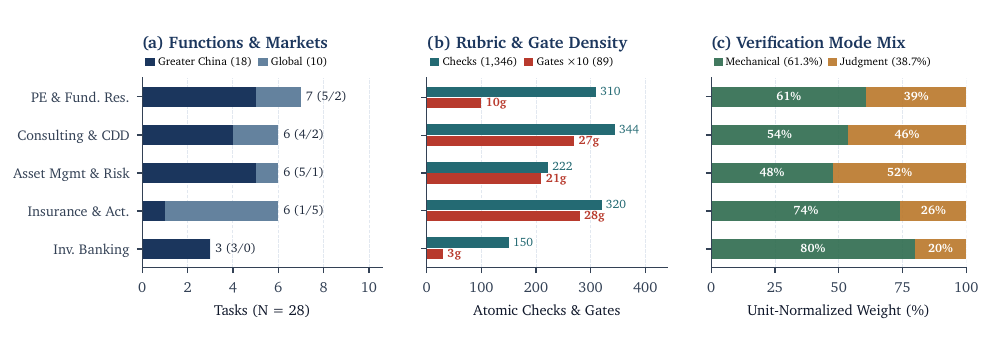}
  \caption{\textbf{Quantitative profile of the 28-unit \benchname{} suite.} \textbf{(a)} Task distribution across five institutional functions and market regimes (18 Greater China, $64.3\%$; 10 global across the US, Netherlands, UK, Canada, and Bermuda, $35.7\%$). \textbf{(b)} Density of atomic binary rubric checks ($1{,}346$ total) and senior-review hard red-line gates ($89$ total, plotted $\times 10$). \textbf{(c)} Unit-normalized weight split between deterministic \emph{Mechanical} ($61.3\%$) and open-ended \emph{Judgment} ($38.7\%$) verification modes across the five verticals.}
  \label{fig:domain_pie}
\end{figure}

We favor depth over shallow item count. \benchname{} comprises \textbf{28 long-horizon deliverable tasks} across five institutional functions, each reproducing a complete assignment requiring half a day to several days for an experienced professional—or even a small team (Figure~\ref{fig:domain_pie}; full per-task metadata in Appendix~\ref{app:ledger}):
\begin{itemize}
  \item \textbf{PE \& Fundamental Research (7 tasks, 25.0\%):} Company and market profile deck and buyout LBO model for a Hong Kong-listed global consumer brand, 3-statement DCF valuation and post-submission supervisor-email model update for a leading A-share consumer-staples company, take-private underwriting model and IC market deck for a US-listed cloud-storage company, and thematic research on fundamental and valuation divergence across 42 listed A-share banks.
  \item \textbf{Strategy Consulting \& Commercial Due Diligence (Consulting \& CDD, 6 tasks, 21.4\%):} Bottom-up China O2O home-repair market sizing, China consumer survey design and engineering validation model for a global luggage group, cosmetic-packaging manufacturer SKU lifecycle and cohort margin analysis, 2030 corporate strategy RFP pitch package for an A-share industrial-materials group, and multi-division margin benchmarking and workforce/G\&A efficiency assessments for a European industrial-technology group.
  \item \textbf{Asset Management \& Risk (AM \& Risk, 6 tasks, 21.4\%):} Four-round position review for an A-share biopharma contract research and manufacturing (CDMO) company under US biosecurity legislative shocks, semiconductor memory cycle-peak exposure decision across US/KR/A-share names, pre-earnings implied-expectation backing-out for a US mega-cap technology company, mutual-fund continuous redemption deleveraging plan, intraday RMB 100M redemption-shock execution and anti-hindsight review, and four-round hybrid-fund performance attribution.
  \item \textbf{Insurance \& Actuarial (Insurance, 6 tasks, 21.4\%):} Seven-stage UK annuity longevity experience study, Bermuda (BMA) top reinsurer asset-liability management (ALM) consolidation, 376K-row Canadian commercial auto reserving and ratemaking, US public-university DB pension valuation, US life insurer RBC capital and dividend planning, and PRC P\&C quarterly financial close and reinsurance reconciliation.
  \item \textbf{Investment Banking (IBD, 3 tasks, 10.7\%):} STAR Market IPO prospectus review for a domestic machine-vision issuer, domestic industrial client-coverage and deal-origination memo, and scheme-of-arrangement take-private cap-table, investor cost-basis, and voting-threshold model for a Hong Kong-listed company.
\end{itemize}

\paragraph{Multi-Period Structure, Point-in-Time Discipline, and Jurisdictions.}
Each task executes inside an offline staged data room containing 1 to 587 files, with three paired or sequential deliverables building on an evolving corporate or portfolio workspace—the two-turn A-share consumer-staples DCF, the US cloud-storage underwriting-to-IC pair, and the two-stage mutual-fund redemption pair (pre-shock deleveraging plan followed by intraday execution and anti-hindsight review). Three task families unfold across two to four sequential rounds with round-specific decision cutoffs: the A-share consumer-staples valuation (2 turns, scored as two sequential units), the biopharma legislative-shock position review (4 rounds), and the hybrid-fund performance attribution (4 rounds). In the two four-round buy-side tasks, multi-period research archives coexist in the workspace from initialization while each round binds to its own historical cutoff—stress-testing \emph{point-in-time (PiT) temporal discipline} (isolating post-cutoff filings in earlier rounds) and \emph{ex-ante} review free of hindsight bias from subsequent price moves. Geographically, \textbf{18 tasks (64.3\%)} are anchored in Greater China (15 Mainland China / A-share—including one hybrid-fund attribution task spanning both Mainland and Hong Kong equities—and 3 Hong Kong / HKEX, testing CAS accounting, consumption tax, registration-based IPO disclosures, Hong Kong privatization rules, and onshore fund liquidity limits such as 65\% equity floors and 10\% ADV caps), while \textbf{10 tasks (35.7\%)} span the US (5), the Netherlands (2), the UK (1), Canada (1), and Bermuda (1); cross-market portfolio assignments (such as the US/KR/A-share semiconductor cycle decision) are classified by the primary fund or research-desk domicile.

\paragraph{Less- vs.\ More-Specified Prompt Pairs.}\label{subsec:dual_prompt}
Each paired task provides two specifications over the identical workspace: a \textbf{Brief} prompt simulating a supervisor's natural assignment to a mid-level professional (stating target, cutoff date, objective, and deliverables while omitting routine methodology and data-cleaning warnings), and a \textbf{Detailed} prompt expanding step-by-step analytical modules, domain conventions, reconciliation checks, and formatting rules akin to an intern onboarding guide. Both prepend a shared \textbf{Neutral Environment Preamble} standardizing input/output paths, strictly offline execution without user-clarification tools (requiring documented assumptions from authoritative files), and explicit error reporting if required files are unreadable. Across both sell-side and buy-side desks, this contrast isolates unstated \emph{Financial Sense} (\S\ref{subsec:fair_brief})—from statutory tax and accounting conventions to separating headline momentum or sell-side consensus from \emph{market-implied (priced-in) expectations} and leading-indicator divergence.

\paragraph{Polluted Workspaces and Authoritative Source Discipline.}\label{subsec:workspace}
Workspaces stage realistic research drives and VDRs (1--587 files; e.g., multi-year statutory filings, regulatory circulars, scanned reports, expert call notes, broker models, and raw transaction ledgers) embedding five practitioner-sourced conflict classes: (1) \textbf{version supersession and mid-course amendments}, (2) \textbf{vendor exports vs.\ audited statutory filings}, (3) \textbf{accounting and period scope traps} (e.g., captive finance-arm interest, LTM vs.\ FY exit EBITDA, VAT-inclusive vs.\ net figures), (4) \textbf{legacy faulty analyst workbooks} (hardcoded overrides, broken links, cash plugs), and (5) \textbf{peer and cross-project distractors}. Following ATLAS-Finance~\citeyearpar{atlas2026} and DAYJOB~\citeyearpar{dayjob2026}, every seeded conflict admits a unique authoritative source inside the workspace; adherence to statutory source priority, duplicate-record purging, and currency/period consistency is enforced directly inside each workspace through native \emph{Data Grounding} red-line gates (\S\ref{subsec:clean_vs_dirty}).

\subsection{Practitioner Co-Creation Pipeline and Quality Control}\label{sec:construction}

To build tasks that reflect live institutional standards while remaining deterministic and leak-free offline, we established an expert co-creation platform and a four-stage closed-loop workflow pairing judgment-intensive review protocols with deterministic forensic scripts (Figure~\ref{fig:cocreation}):

\begin{figure}[t]
  \centering
  \includegraphics[width=\textwidth]{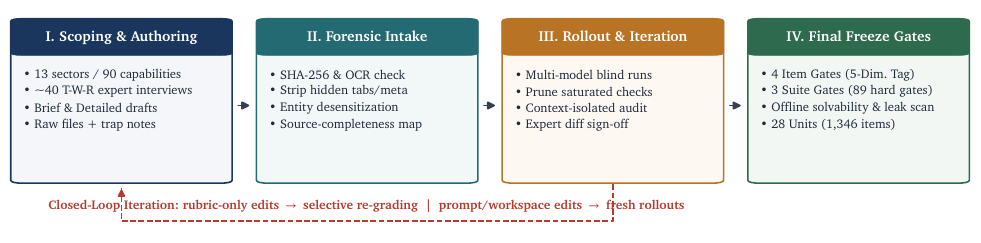}
  \caption{\textbf{Closed-loop practitioner co-creation and quality-control pipeline of \benchname{}.} Starting from first-principles financial value-chain decomposition (13 sectors, 42 sub-industries, 90 atomic capabilities) and $\sim$40 \emph{Task--World--Rubric} expert interviews, candidate workflows pass through deterministic forensic intake, multi-model blind rollouts with context-isolated rubric pre-audits, and four item-level plus three suite-level freeze gates, yielding 28 frozen scoring units ($1{,}346$ atomic checks, including 89 hard red-line gates).}
  \label{fig:cocreation}
\end{figure}

\begin{enumerate}
  \item \textbf{Practitioner Scoping \& Task Authoring:} Senior practicing specialists co-define high-value functional workflows and author candidate task packages on our Co-Creation Hub—supplying a natural Brief dispatch, an expanded Detailed prompt, raw workspace attachments with documented traps, and initial grading criteria capturing dealbreakers and recurring analyst errors.
  \item \textbf{Forensic Intake, Desensitization, and Requirement Mapping:} Upon intake, deterministic scripts inventory files, compute SHA-256 digests, verify PDF text layers, and scan spreadsheets for hidden sheets, cell comments, author metadata, and unauthorized post-cutoff timestamps to strip answer leakage or authoring traces—while preserving the intentionally seeded historical supersessions and legacy workbook defects defined in \S\ref{subsec:workspace}. Where live deal data cannot be redistributed, we desensitize entities/scales or synthesize realistic records from expert-supplied schemas and re-verify realism with the expert. An intake audit maps every prompt requirement to its authoritative workspace source to confirm offline completeness.
  \item \textbf{Multi-Model Rollout and Iterative Expert Sign-Off:} Closed- and open-weight models execute offline rollouts across both Brief and Detailed prompts. Combining the expert's initial criteria, the requirement-to-source map, and diagnostic observations from model rollouts, our team drafts version-2 discriminative binary rubrics (pruning saturated boilerplate checks, reconciling valid alternative conventions, and resolving wording ambiguities), runs a context-isolated rubric pre-audit, and returns anonymized model deliverables, item-level deductions, and workspace diffs to the authoring expert. Tasks iterate across rounds until expert sign-off: rubric-only edits trigger selective re-grading, whereas any prompt or workspace change triggers fresh rollouts.
  \item \textbf{Four-Item and Three-Suite Final Freeze Gates:} Before repository freeze, every rubric item must pass four checks—\textbf{Correctness} (aligned with source filings and domain rules), \textbf{Capability \& Mode Classification} (each atomic check tagged cleanly along our five institutional capability dimensions and \emph{Mechanical} vs.\ \emph{Judgment} verification modes, while pruning idiosyncratic stylistic preferences lacking institutional consensus under Brief dispatches), \textbf{Offline Solvability} (verified via deterministic requirement-to-source mapping, offline sandbox rollout audits, and authoring-expert sign-off), and \textbf{Declarative Gradability} (phrased as objective target states with explicit file/sheet/page coordinates, units, periods, and tolerances rather than ambiguous yes/no questions). Each full task rubric additionally passes \textbf{Non-Redundancy} (one error penalized once), \textbf{Non-Conflict}, and \textbf{Gate Calibration} checks, followed by final leakage scanning and exclusion of finalized rubrics and evaluation packages from internal training sets (\S\ref{subsec:contamination}). Discarded pilot items are audited to avoid adversarial filtering bias (cf.~\citealp{simpleqa2024}), with authoring-expert sign-off guarding against rubric overfitting (\S\ref{subsec:limitations}).
\end{enumerate}

\subsection{Rubric Architecture and Dual-Track Scoring Protocol}\label{sec:scoring}\label{subsec:rubric_taxonomy}\label{subsec:gating}

\paragraph{Dual-Axis Rubric Taxonomy (Five Institutional Capabilities $\times$ Mechanical vs.\ Judgment) and Hard Red-Line Gates.}
Across the 28 frozen scoring units, \benchname{} contains \textbf{1,346 atomic binary checks} (20--96 items per unit; standard positive weights $w_i \in \{1, 3, 5\}$, with pure red-line gate sentinels at $w_i = 0$), 100\% classified along two orthogonal diagnostic axes (Table~\ref{tab:capability_profile}):
\begin{itemize}
  \item \textbf{Axis 1 — Five Institutional Capability Dimensions:} Progressing from foundational delivery hygiene to open-ended judgment (while retaining backward-compatible fine-grained rubric subcodes \texttt{1, 2, 3a, 3b, 4a, 4b, 5}), every check maps cleanly onto one zero-empty-task dimension:
  \textbf{Delivery \& Presentation} ($137$ items, $6.4\%$ mean unit weight)—required artifacts, tabs, and sections delivered and parseable, institutional layout and color conventions, zero display errors, and client redaction or survey brand-blinding hygiene;
  \textbf{Data Grounding} ($284$ items, $19.5\%$)—extracting historical statutory anchors, resolving multi-source or version conflicts, filtering duplicate or voided tables, obeying cutoff dates, and zero fabrication;
  \textbf{Quantitative Accuracy} ($400$ items, $32.3\%$)—domain accounting, tax, regulatory, and actuarial computation, including three-statement balancing, EV-to-equity bridges, LTM/FY alignment, CAS tax/contract-liability/finance-arm adjustments, HK Takeovers Code Rule~2.10, NAIC RBC lookbacks, actuarial triangles, and mortality AvE;
  \textbf{Auditability \& Consistency} ($144$ items, $10.2\%$)—live formula linkages (zero pasted floats), driver-perturbation propagation, multi-turn \texttt{v1}/\texttt{v2} wiring, script/SQL reproducibility, and internal cross-section or cross-artifact numerical tie-outs (\texttt{.xlsx} $\leftrightarrow$ \texttt{.docx}/\texttt{.pptx}/\texttt{.csv}); and
  \textbf{Professional Judgment} ($381$ items, $31.7\%$)—business driver decomposition, defensible forward assumptions within calibrated intervals, refuting flawed priors or hindsight bias, risk/counter-thesis depth, and mandate-aligned recommendations.
  \item \textbf{Axis 2 — Verification Mode (\emph{Mechanical} vs.\ \emph{Judgment}):} Directly reflecting the structural-vs.-judgment split raised by practitioners (\S\ref{sec:intro}, \S\ref{subsec:motivation}), each item is labeled as either \textbf{Mechanical} ($875$ items, $61.3\%$ unit-normalized positive weight—unique objective anchor, deterministic rule, formula AST check, or exact recalculation from stated inputs) or \textbf{Judgment} ($471$ items, $38.7\%$—expert-calibrated defensible interval, acceptable modeling set, or qualitative analytical coherence). Zero-shot classification across all $1{,}346$ items achieves $79.6\%$ agreement with author-supplied verification labels ($n=103$) and $79.7\%$ macro-category agreement with author-supplied rubric categories ($n=291$).
\end{itemize}

\begin{table}[t]
  \centering
  \scriptsize
  \begin{threeparttable}
    \caption{Dual-axis capability profile of all $1{,}346$ atomic rubric items across the 28 scoring units of \benchname{} (28-unit equal-weighted positive weight shares, \%). \textbf{Panel A} characterizes the five institutional capability dimensions (progressing from foundational delivery hygiene to professional judgment) and their verification-mode split; \textbf{Panel B} shows how institutional verticals span a clear spectrum from deterministic mechanical verification (IBD, Insurance) to open-ended judgment (AM \& Risk, Consulting \& CDD, PE \& Fundamental Research).}
    \label{tab:capability_profile}
    \setlength{\tabcolsep}{2.8pt}
    \renewcommand{\arraystretch}{1.08}
    \begin{tabular*}{\textwidth}{@{\extracolsep{\fill}}lcccccc@{}}
      \toprule
      \multicolumn{7}{@{}l}{\textbf{Panel A: Global Distribution Across Five Institutional Capability Dimensions ($N=1{,}346$ Atomic Items)}} \\
      \midrule
      \textbf{Institutional Capability Dimension} & \textbf{Items} & \textbf{Item \%} & \textbf{Unit Wt.\ \%} & \textbf{Mech.\ \%} & \textbf{Judg.\ \%} & \textbf{Subcodes} \\
      \midrule
      Delivery \& Presentation    & 137 & 10.2\% &  6.4\% & 86.1\% & 13.9\% & \texttt{1, 2, 4b} \\
      Data Grounding              & 284 & 21.1\% & 19.5\% & 91.9\% &  8.1\% & \texttt{3a, 4b} \\
      Quantitative Accuracy       & 400 & 29.7\% & 32.3\% & 84.5\% & 15.5\% & \texttt{3b} \\
      Auditability \& Consistency & 144 & 10.7\% & 10.2\% & 95.8\% &  4.2\% & \texttt{4a, 3b} \\
      Professional Judgment       & 381 & 28.3\% & 31.7\% &  5.2\% & 94.8\% & \texttt{5} \\
      \midrule
      \textbf{All 28 Scoring Units Total / Mean} & \textbf{1,346} & \textbf{100.0\%} & \textbf{100.0\%} & \textbf{61.3\%} & \textbf{38.7\%} & \textbf{7 subcodes} \\
      \midrule
      \multicolumn{7}{@{}l}{\textbf{Panel B: Capability Fingerprints Across Five Institutional Functions (Unit-Normalized Weight \%)}} \\
      \midrule
      \textbf{Institutional Function (Units)} & \makecell[bc]{\textbf{Deliv.\ \&}\\\textbf{Present.}} & \makecell[bc]{\textbf{Data}\\\textbf{Ground.}} & \makecell[bc]{\textbf{Quant.}\\\textbf{Acc.}} & \makecell[bc]{\textbf{Audit.\ \&}\\\textbf{Consist.}} & \makecell[bc]{\textbf{Prof.}\\\textbf{Judg.}} & \textbf{Mech.\ / Judg.} \\
      \midrule
      Investment Banking (IBD, 3)         &  3.9\% & \textbf{54.9\%} & 19.9\% &  3.0\% & 18.4\% & \textbf{79.7\%} / 20.3\% \\
      Insurance \& Actuarial (6)          &  7.2\% & 15.0\% & \textbf{50.2\%} &  9.4\% & 18.2\% & \textbf{74.2\%} / 25.8\% \\
      PE \& Fundamental Research (7)      &  6.1\% & 14.1\% & 29.3\% & \textbf{14.4\%} & 36.1\% & 60.8\% / 39.2\% \\
      Consulting \& CDD (6)               & \textbf{11.5\%} & 17.1\% & 25.1\% & 10.5\% & 35.8\% & 53.5\% / 46.5\% \\
      Asset Management \& Risk (6)        &  2.3\% & 14.8\% & 31.1\% &  9.3\% & \textbf{42.6\%} & 47.7\% / \textbf{52.3\%} \\
      \bottomrule
    \end{tabular*}
    \begin{tablenotes}[flushleft]
      \scriptsize
      \item \textit{Notes:} Panel A Mech./Judg.\ columns show item-count percentages within each bucket ($875$ Mechanical / $471$ Judgment total); the bottom row and Panel B report 28-unit equal-weighted positive weight shares (zero-weight veto gates with $w=0$ are counted in item totals without entering positive weight shares, and negative-gate sentinels are normalized so they do not skew positive capability proportions). Backward-compatible subcodes map onto fine-grained evaluation axes: \texttt{1} Instruction, \texttt{2} Presentation, \texttt{3a} Data, \texttt{3b} Calculation, \texttt{4a} Process/Formula, \texttt{4b} Safety/Blinding, \texttt{5} Judgment.
    \end{tablenotes}
  \end{threeparttable}
\end{table}

To reflect the weakest-link reality of institutional sign-off~\cite{atlas2026,btb2026}, domain authors designate \textbf{89 hard red-line gates} (0--6 per unit; 1--6 across 27 of the 28 scoring units) whose violation forces immediate senior-review rejection: missing/unparseable deliverables or pasted static numbers (\emph{Delivery \& Presentation} / \emph{Auditability \& Consistency}), broken three-statement balances or EV-to-equity bridges (\emph{Quantitative Accuracy}), data-room contamination from duplicate, superseded, or wrong-entity tables (\emph{Data Grounding}), and temporal, statutory, contractual, or respondent-blinding breaches including post-cutoff lookahead and hindsight-biased review. All 89 hard red-line gates are embedded directly within the $1{,}346$ atomic rubric items ($G_t \subset I$, details in Appendix~\ref{app:ledger}), with pure veto gates carrying $w_i = 0$ so they enforce binary rejection without altering positive capability weights. Because idiosyncratic stylistic preferences without institutional consensus are pruned during Stage~4 freeze-gate review and \emph{Delivery \& Presentation} accounts for only $6.4\%$ of total rubric weight, Brief dispatches are evaluated against the identical institutional standard without being penalized for arbitrary formatting conventions.

\paragraph{Per-Judge Dual-Track Scoring (\texorpdfstring{$\mathcal{S}$ vs.\ $\mathcal{S}^-$}{S vs. S-}) and Capability Attribution.}\label{subsec:dynamic_check}\label{subsec:metrics}\label{subsec:fair_brief}
Because analyst agreement on point valuation assumptions is low~\cite{gaugev2_2026}, judgment-bearing inputs (e.g., WACC, terminal growth, exit multiple, loss tail factor) are graded against \textbf{expert-calibrated defensible intervals paired with written rationale}. On spreadsheet and SQLite modeling tasks, we further incorporate \textbf{programmatic dynamic perturbation checks}~\cite{bluefin2026} that mutate upstream drivers in headless LibreOffice or Python to verify live downstream propagation, supplying deterministic pass/fail evidence for the corresponding rubric items alongside agentic inspection. Each trial $r \in \{1,\dots,N_{\text{run}}\}$ of scoring unit $t$ under prompt variant $v \in \{\text{brf}, \text{det}\}$ is evaluated independently by a cross-family jury of $J=3$ in-sandbox agent judges (\S\ref{sec:judge}). Letting $p_{i,j}^{(r)}(v) \in \{0,1\}$ denote judge $j$'s binary verdict on atomic rubric check $i \in I$, and $p_{g,j}^{(r)}(v) \in \{0,1\}$ denote the binary pass/fail verdict on each hard red-line gate $g \in G_t \subset I$ (with deterministic script-verified gates yielding identical outcomes across all $J$ judges), judge $j$'s ungated weighted score is $\mathcal{S}^-_{t,j,r}(v) = 100 \cdot \sum_{i \in I} w_i p_{i,j}^{(r)}(v) / \sum_{i \in I} w_i$. Rather than applying a brittle post-hoc majority-vote cliff, each judge enforces dealbreaker gating independently (\texttt{per\_judge}) prior to jury and multi-trial averaging:
{\small
\begin{equation}\label{eq:dual_track_scoring}
  \mathcal{S}_t(v) = \frac{1}{N_{\text{run}}}\sum_{r=1}^{N_{\text{run}}} \left(\frac{1}{J}\sum_{j=1}^{J} \mathbf{1}\!\left[\forall g \in G_t,\; p_{g,j}^{(r)}(v)=1\right] \cdot \mathcal{S}^-_{t,j,r}(v)\right), \qquad
  \mathcal{S}^-_t(v) = \frac{1}{N_{\text{run}} J}\sum_{r=1}^{N_{\text{run}}}\sum_{j=1}^{J} \mathcal{S}^-_{t,j,r}(v),
\end{equation}}
paired with the judge-instance \textbf{Gate Pass Rate} $\text{GPR}_t(v) = \frac{1}{N_{\text{run}} J}\sum_{r,j}\mathbf{1}[\forall g \in G_t,\; p_{g,j}^{(r)}(v)=1]$. Overall leaderboard metrics $\mathcal{S}(v)$, $\mathcal{S}^-(v)$, and $\text{GPR}(v)$ average $\mathcal{S}_t(v)$, $\mathcal{S}^-_t(v)$, and $\text{GPR}_t(v)$ equally across the 28 scoring units. Reporting gated $\mathcal{S}(v)$ (primary leaderboard metric) alongside ungated $\mathcal{S}^-(v)$ quantifies both senior-review usability and partial rubric progress while achieving higher cross-trial signal-to-noise ratio than hard majority-vote zero-outs (\S\ref{subsec:judge_meta}).

To diagnose \emph{where} capabilities break down without weight-dilution artifacts across uneven dimension sizes, we partition $I = \bigsqcup_{b \in \mathcal{C}} I_b = I_{\text{Mech}} \sqcup I_{\text{Judg}}$ (where $\mathcal{C}$ denotes the five capability dimensions) and track \textbf{within-category weighted pass rates} $R_c(v)$, \textbf{prompt-guidance gains} $\Delta_c$, and the \textbf{Mechanical--Judgment scissors gap} $\GammaMJ(v)$:
{\small
\begin{equation}\label{eq:capability_decomp}
  R_c(v) = 100 \cdot \frac{\sum_{i \in I_c} w_i \, \bar{p}_i(v)}{\sum_{i \in I_c} w_i}, \qquad
  \Delta_c = R_c(\text{det}) - R_c(\text{brf}), \qquad
  \GammaMJ(v) = R_{\text{Mech}}(v) - R_{\text{Judg}}(v),
\end{equation}}
for $c \in \mathcal{C} \cup \{\text{Mech}, \text{Judg}\}$. This formulation directly measures autonomous proficiency ($R_c(\text{brf})$), cue-dependent guidance sensitivity ($\Delta_c$), execution-bound ceilings ($100 - R_c(\text{det})$), and the empirical spread between deterministic mechanical execution and open-ended institutional judgment ($\GammaMJ$).

\section{Evaluation Setup}\label{sec:setup}

To ensure cross-vendor fairness, strict reproducibility, and transparent failure accounting across proprietary flagships and open-weight models, we execute all tasks under a standardized containerized evaluation protocol.

\subsection{Evaluated Model Matrix and Execution Controls}\label{subsec:models}

The main evaluation matrix covers eight frontier models spanning three proprietary US families---Claude Opus 5.5 (thinking-max), GPT-6.2 Sol (thinking-max), GPT-6.2 Astra (thinking-max), Gemini-4 Neon, and Gemini-4 Carbon---and three open-weight / Greater China frontier models---MiniMax M4 (our internal preview checkpoint), Kimi K3.1 Pro, and DeepSeek-V4.1 Flash (hereafter DeepSeek-V4.1). Each prompt variant executes across $N_{\mathrm{run}} = 3$ independent container trials (28 units $\times$ 2 briefs $\times$ 8 models $\times$ 3 runs = 1,344 trajectories), strictly offline with user-clarification tools disabled and a task-specific 6--12 hour wall-clock cap. Consistent with our infrastructure-failure governance, failed or empty sessions caused by upstream platform errors or provider safety-policy false positives are excluded or rerun; genuine capability failures (wall-clock timeout without deliverables or delivering code without the required report) are scored 0.
\begin{itemize}
  \item \textbf{Reasoning Budget \& Multi-Trial Replication:} Every model runs at its highest standard reasoning effort tier with a uniform \texttt{1M}-token context window, \texttt{128k} maximum output tokens per turn, and a \texttt{6--12h} task-specific container wall-clock budget. The two four-round buy-side tasks (CDMO policy tracking and hybrid-fund attribution) are each scored as a single integrated unit across all four rounds, whereas the two-turn A-share consumer-staples DCF and two-stage mutual-fund redemption tasks are split into sequential units (\texttt{T1/T2} and Stage~1/2) to isolate state-propagation cliffs directly; every \texttt{(scoring unit, prompt variant)} cell executes across $N_{\text{run}}=3$ independent trials, graded independently by $J=3$ cross-family judges for $\sim$4{,}000 in-sandbox grading sessions.
  \item \textbf{Offline Isolation \& Anti-Shortcut Rules:} Containers execute with external network access disabled, user-clarification tools disabled, and subagent spawning disabled so scores measure single-agent long-horizon planning and self-verification under identical budgets.
  \item \textbf{Infrastructure vs.\ Capability Failure Governance:} We strictly distinguish upstream platform anomalies—such as transient API transport errors or provider safety-filter false positives (\texttt{safeguards flagged} triggered on benign workforce-restructuring or competitive due-diligence files), which are re-executed or excluded with full audit logging—from agent capability failures (wall-clock timeouts yielding empty output directories or script-only submissions missing required reports), which receive zero credit under their respective gates.
\end{itemize}

\subsection{Containerized Sandboxes and Production CLI Harnesses}\label{subsec:harness}

Following recent containerized agent benchmarks~\cite{terminalbench2026,btb2026,atlas2026}, \textbf{\benchname{} executes every trial inside a reproducible, isolated Linux container}. Multi-hour data-room assignments routinely span hundreds of tool calls, requiring production-grade context auto-compaction alongside multi-turn reasoning state preservation. To avoid cross-protocol translation overhead on the main leaderboard, each model executes under the production CLI native to its primary endpoint protocol: OpenAI Responses-native models (\textbf{GPT-6.2 Sol} and \textbf{GPT-6.2 Astra}) run under \textbf{Codex CLI} (\texttt{v0.167}), while the remaining six models execute under \textbf{Claude Code} (\texttt{v2.1}), with both harnesses restricted to core file manipulation and shell execution under identical permission gates. Every task container pre-installs an identical workstation stack—Python 3.11 scientific libraries, \texttt{openpyxl}, \texttt{python-docx}, \texttt{python-pptx}, \texttt{sqlite3}, headless LibreOffice (\texttt{v24.2}) for spreadsheet formula recalculation and PDF rendering, and OCR/PDF parsers—allocated 4 vCPUs and 8 GiB RAM.

\paragraph{Multi-Period Execution Protocol.}
On the multi-round portfolio-management tasks (\S\ref{subsec:overview}), all rounds run sequentially inside a single persistent container session with multi-period archives staged upfront; adherence to each round's cutoff date—rather than external file hiding—is audited at grading time under \emph{Data Grounding} and temporal red-line gates (\S\ref{sec:scoring}).
\section{Main Experimental Results}\label{sec:results}

\begin{figure}[t]
  \centering
  \includegraphics[width=\textwidth]{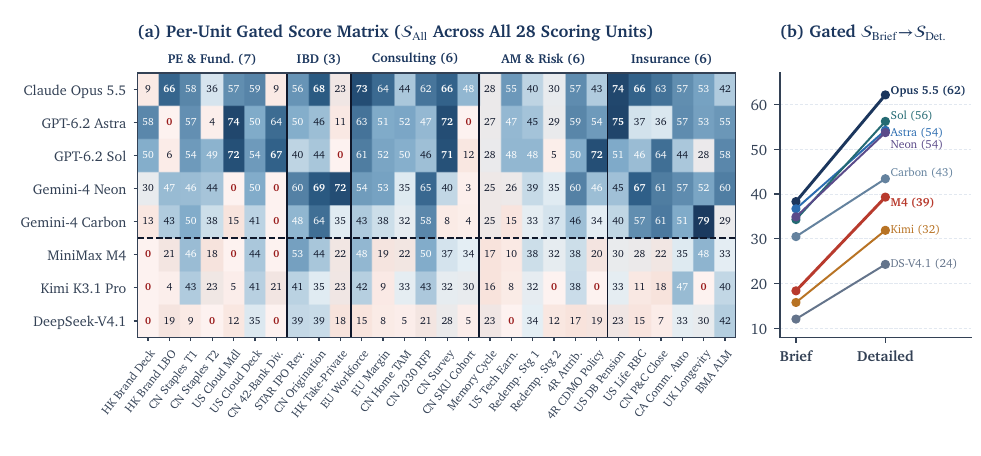}
  \caption{\textbf{Unit-level gated score matrix and prompt-specification trajectories across \benchname{}.} \textbf{(a)} Per-unit \texttt{per\_judge} gated scores ($\mathcal{S}_{\text{All}}$) across all 8 models and 28 desensitized scoring units grouped by institutional function (ordered identically to Appendix Table~\ref{tab:appendix_ledger}; bold red \texttt{0} marks complete dealbreaker wipeouts). Four different frontier models lead at least one vertical, while MiniMax M4 leads the open-weight/PRC tier across all three 28-unit gated aggregates and four of five verticals. \textbf{(b)} Paired Brief-to-Detailed gated trajectories ($\mathcal{S}_{\text{Brief}} \to \mathcal{S}_{\text{Detailed}}$), showing universal $+12.2$ to $+23.8$-point specification gains.}
  \label{fig:main_heatmap}
\end{figure}

Table~\ref{tab:main_results} and Figure~\ref{fig:main_heatmap} present the unified dual-track evaluation results across all 28 scoring units and eight frontier models, pairing our primary \texttt{per\_judge} gated score ($\mathcal{S}$, enforcing 89 senior-review hard red-line gates) with raw ungated $1/3/5$-weighted scores ($\mathcal{S}^-$) on the identical deliverables. Three headline findings emerge.

\begin{table}[t]
  \centering
  \scriptsize
  \begin{threeparttable}
    \caption{Main dual-track evaluation results across all 28 scoring units of \benchname{} ($N_{\text{run}}=3$ trials per variant, graded by a cross-family 3-judge jury). \textbf{Gated ($\mathcal{S}$)} enforces \texttt{per\_judge} hard red-line dealbreaker gates (89 hard red-line gates); \textbf{Ungated ($\mathcal{S}^-$)} reports raw $1/3/5$-weighted scores on the identical deliverables. Best overall per column in \textbf{bold}; best open-weight/PRC model \underline{underlined}.}
    \label{tab:main_results}
    \setlength{\tabcolsep}{1.7pt}
    \renewcommand{\arraystretch}{1.10}
    \begin{tabular*}{\textwidth}{@{\extracolsep{\fill}}lccccc ccc ccccc@{}}
      \toprule
      \multirow{2}{*}{\textbf{Evaluated Model}} &
      \multicolumn{5}{c}{\textbf{28-Unit Gated Score ($\mathcal{S}$, Primary)}} &
      \multicolumn{3}{c}{\textbf{28-Unit Ungated ($\mathcal{S}^-$)}} &
      \multicolumn{5}{c}{\textbf{Gated Score by Function ($\mathcal{S}_{\text{All}}$)}} \\
      \cmidrule(lr){2-6} \cmidrule(lr){7-9} \cmidrule(lr){10-14}
      & \textbf{Brief} & \textbf{Det.} & \textbf{All} & \textbf{95\% CI} & \textbf{$\Delta_{L-S}$} &
        \textbf{Brief} & \textbf{Det.} & \textbf{All} &
        \makecell[bc]{\textbf{PE \&}\\\textbf{Fund. (7)}} &
        \makecell[bc]{\textbf{Cons.}\\\textbf{\& CDD (6)}} &
        \makecell[bc]{\textbf{AM \&}\\\textbf{Risk (6)}} &
        \makecell[bc]{\textbf{Insur.}\\\textbf{(6)}} &
        \makecell[bc]{\textbf{IBD}\\\textbf{(3)}} \\
      \midrule
      \multicolumn{14}{@{}l}{\textit{Proprietary International Flagships}} \\
      Claude Opus 5.5           & \textbf{38.3} & \textbf{62.1} & \textbf{50.2} & {\tiny[43.5, 56.4]} & +23.8 & \textbf{59.4} & \textbf{75.2} & \textbf{67.3} & 41.9 & \textbf{59.5} & 42.1 & \textbf{59.3} & 48.9 \\
      GPT-6.2 Astra             & 36.7 & 54.2 & 45.5 & {\tiny[37.6, 52.8]} & +17.5 & 57.5 & 73.0 & 65.2 & 44.0 & 47.4 & \textbf{43.5} & 52.2 & 35.5 \\
      GPT-6.2 Sol               & 34.3 & 56.2 & 45.3 & {\tiny[37.8, 52.1]} & +21.9 & 54.1 & 72.9 & 63.5 & \textbf{50.3} & 48.5 & 41.7 & 48.4 & 28.1 \\
      Gemini-4 Neon             & 34.9 & 53.7 & 44.3 & {\tiny[36.9, 51.2]} & +18.8 & 55.1 & 71.3 & 63.2 & 31.1 & 41.5 & 38.4 & 57.0 & \textbf{66.9} \\
      Gemini-4 Carbon           & 30.5 & 43.4 & 37.0 & {\tiny[30.1, 43.8]} & +12.9 & 54.0 & 68.1 & 61.1 & 28.5 & 30.6 & 31.5 & 52.8 & 48.7 \\
      \midrule
      \multicolumn{14}{@{}l}{\textit{Open-Weight \& PRC Frontier Models}} \\
      MiniMax M4                & \underline{18.4} & \underline{39.3} & \underline{28.9} & {\tiny[23.3, 34.4]} & +20.9 & \underline{43.2} & 58.3 & \underline{50.8} & 18.4 & \underline{35.0} & \underline{25.7} & \underline{32.7} & \underline{39.8} \\
      Kimi K3.1 Pro             & 15.8 & 31.9 & 23.8 & {\tiny[18.0, 29.6]} & +16.1 & 40.4 & \underline{60.1} & 50.2 & \underline{19.7} & 31.5 & 15.8 & 24.6 & 32.9 \\
      DeepSeek-V4.1 Flash       & 12.1 & 24.3 & 18.2 & {\tiny[13.5, 23.0]} & +12.2 & 35.2 & 50.9 & 43.1 & 10.9 & 13.7 & 17.6 & 25.0 & 31.8 \\
      \midrule
      \textbf{8-Model Mean}     & 27.6 & 45.7 & 36.6 & --- & +18.0 & 49.8 & 66.2 & 58.0 & 30.6 & 38.5 & 32.0 & 44.0 & 41.6 \\
      \bottomrule
    \end{tabular*}
    \begin{tablenotes}[flushleft]
      \scriptsize
      \item \textit{Notes:} \textbf{All} $= 0.5 \times \text{Brief} + 0.5 \times \text{Detailed}$; reported means and pairwise differences are computed prior to one-decimal rounding. 28-unit aggregates weight all 28 scoring units equally (PE \& Fundamental Research: 7 units; Consulting \& CDD: 6; AM \& Risk: 6; Insurance: 6; IBD: 3). \textbf{95\% CI} reports task-clustered nonparametric bootstrap confidence intervals over the 28 scoring units ($B=10{,}000$ resamples) on gated \textbf{All} (\S\ref{sec:results}). MiniMax M4 denotes our internal preview checkpoint evaluated on this suite (\S\ref{subsec:models}).
    \end{tablenotes}
  \end{threeparttable}
\end{table}

\paragraph{Finding 1: Surface Partial Credit Masks a Steep Dealbreaker Cliff Under Realistic Dispatches.}
Evaluated solely on ungated partial credit ($\mathcal{S}^-$), proprietary flagships appear moderately capable even on terse Brief dispatches, averaging $54.0$--$59.4$ overall (and $68.1$--$75.2$ on Detailed playbooks). Once senior-review dealbreaker gates are enforced, however, \textbf{Brief scores plunge by $19.8$ to $24.8$ points across every evaluated model, leaving zero models at or above $40/100$ under realistic delegation} (8-model Brief mean drops from $49.8$ ungated to $27.6$ gated). Claude Opus 5.5 leads gated Brief at $38.3$, followed by GPT-6.2 Astra ($36.7$), Gemini-4 Neon ($34.9$), and GPT-6.2 Sol ($34.3$), while open-weight and PRC models range from $12.1$ to $18.4$. Across PE \& Fundamental Research and IBD Brief runs, $47.9\%$ of judge-instances trigger a red-line wipeout; in Asset Management \& Risk, all eight models score $0.0$ on Gated Brief when executing an intraday RMB 100M fund redemption, and all five proprietary flagships score $0.0$ when sizing semiconductor memory cycle-peak exposure (where only MiniMax M4 at $13.7$ and DeepSeek-V4.1 at $4.0$ clear all gates, yielding a $2.2$ eight-model mean). This mirrors the severe usability chasm documented independently on ATLAS-Finance ($10.7\%$ strict pass)~\cite{atlas2026}, BankerToolBench ($16.0\%$ \PassAtOne{} in the original study)~\cite{btb2026}, and DAYJOB-Finance ($23.9\%$)~\cite{dayjob2026}: frontier agents reliably generate rich spreadsheets and executive prose, yet repeatedly commit single-point dealbreakers that force immediate rework.

\paragraph{Finding 2: Universal Specification Sensitivity—Detailed Playbooks Act as Guardrails on Net, While Exposing Harder Structural Gates.}
Contrary to the hypothesis that prompt underspecification only hurts weaker models, moving from Brief dispatches to Detailed playbooks produces a \textbf{universal $+14.1$ to $+19.7$ point ungated gain and an even larger $+12.2$ to $+23.8$ point gated jump across all eight models} (lifting the 8-model gated mean from $27.6$ to $45.7$, $+18.0$ points). On aggregate, detailed instructions raise gated scores not merely by adding partial rubric credit, but by supplying explicit regulatory and source-hygiene guardrails that sharply cut omission and contamination failures: in Insurance \& Actuarial, mean gate pass rates climb from $61.3\%$ on Brief to $82.3\%$ on Detailed—explaining why the gated gain ($+21.1$) far exceeds the ungated gain ($+12.1$)—and on the STAR Market IPO prospectus review, Brief runs fail the 2019--2021 three-statement tie-out gate on $54/72$ ($75.0\%$) judge-instances ($13.6$ mean gated score), whereas Detailed runs eliminate gate failures entirely ($0/72$, lifting the 8-model gated mean to $83.0$). Across functions, gated specification sensitivity is widest in Insurance \& Actuarial ($+21.1$ gated / $+12.1$ ungated $\DeltaLS$), Consulting \& CDD ($+20.5$ gated / $+22.1$ ungated, $46.5\%$ Judgment weight), and Asset Management \& Risk ($+20.4$ gated / $+18.6$ ungated, $52.3\%$ Judgment weight). Notably, however, this guardrail effect is not uniform on every individual gate: on five of the ten representative gates audited in Table~\ref{tab:gate_failures} (\texttt{LBO-34}, \texttt{Q1-G02}, \texttt{R21}, \texttt{CLOSE\_G5}, \texttt{RBC\_G5}), Detailed pass rates are lower than Brief—a scope-exposure effect analyzed in \S\ref{subsec:clean_vs_dirty}.

\paragraph{Finding 3: Tier Stratification, Statistical Uncertainty, and Cross-Vertical Specialization.}
Task-clustered bootstrap 95\% confidence intervals over the 28 scoring units (Table~\ref{tab:main_results}) clarify three statistically distinct performance tiers rather than brittle point-estimate ranks: (i) a \textbf{top proprietary tier} comprising Claude Opus 5.5 ($50.2$, $[43.5, 56.4]$), GPT-6.2 Astra ($45.5$, $[37.6, 52.8]$), GPT-6.2 Sol ($45.3$, $[37.8, 52.1]$), and Gemini-4 Neon ($44.3$, $[36.9, 51.2]$), whose pairwise differences overlap zero (e.g., Astra$-$Sol $+0.2\ [-5.3,+5.3]$, Opus$-$Astra $+4.7\ [-4.1,+13.5]$); (ii) an \textbf{intermediate tier} led by Gemini-4 Carbon ($37.0$, $[30.1, 43.8]$); and (iii) the \textbf{open-weight and PRC tier} ($18.2$--$28.9$), where \textbf{MiniMax M4 leads all three 28-unit gated aggregates ($18.4$ Brief, $39.3$ Detailed, $28.9$ overall) and four of five verticals} (trailing Kimi K3.1 Pro only in PE \& Fundamental Research, $18.4$ vs.\ $19.7$), converting a narrow ungated edge over Kimi ($50.8$ vs.\ $50.2$) into a statistically significant $+5.0$-point gated lead ($[+0.5, +10.2]$) and outperforming DeepSeek-V4.1 Flash ($18.2$) by $+10.7$ points---even surpassing Gemini-4 Carbon in Consulting \& CDD ($35.0$ vs.\ $30.6$) and outscoring both GPT-6.2 models on gated domestic IBD ($39.8$ vs.\ $28.1$--$35.5$). Crucially, within the top proprietary tier, \textbf{no single model dominates all five institutional functions} (Figure~\ref{fig:main_heatmap}a):
\begin{itemize}
  \item \textbf{Claude Opus 5.5} achieves the highest overall score ($50.2$) and dominates narrative- and synthesis-intensive \textbf{Strategy Consulting \& Commercial Due Diligence} ($59.5$, $+11.0$ over the runner-up), while also posting the highest score in \textbf{Insurance \& Actuarial} ($59.3$; $48.1$ Brief / $70.4$ Detailed, $91.7\%$ GPR);
  \item \textbf{GPT-6.2 Astra} ($45.5$) and \textbf{GPT-6.2 Sol} ($45.3$) post the highest point estimates in quantitative \textbf{Asset Management \& Risk} ($43.5$) and \textbf{PE \& Fundamental Research} ($50.3$), respectively—excelling on the US cloud-storage buyout LBO ($74.4$ vs.\ Opus $56.8$), 42-bank divergence ($66.7$ vs.\ Opus $8.8$), and 4-round CDMO policy tracking (Sol $72.0$ vs.\ Opus $42.8$), yet collapsing to $0.0$--$6.4$ on the HKEX consumer-brand LBO due to unbalanced forecast balance sheets (where Opus scores $65.6$);
  \item \textbf{Gemini-4 Neon} ($44.3$) leads the 3-unit \textbf{Investment Banking} suite ($66.9$, $+18.0$ over Opus $48.9$) and ranks a close second in \textbf{Insurance \& Actuarial} ($57.0$, $83.3\%$ GPR), driven by strong execution on actuarial filings and the HKEX take-private task where four of five proprietary flagships fail to exclude spousal concert-party shares under HK Takeovers Code Rule~2.10 on Detailed runs ($0.0$), whereas Neon passes cleanly ($72.4$).
\end{itemize}
These sharp rank inversions demonstrate why single-vertical benchmarks systematically misestimate general financial capability.

\section{In-Depth Analysis and Failure Attribution}\label{sec:analysis}

To move beyond aggregate leaderboard rankings and diagnose \emph{why} financial agents fail in realistic institutional workflows, we examine five analytical dimensions grounded in our 28-unit dual-track data, full 28-unit five-capability $\times$ \emph{Mechanical}/\emph{Judgment} attribution, 89 red-line dealbreaker audits, and platform-level compute telemetry.

\subsection{Capability Attribution, Mechanical vs.\ Judgment Scissors Gap, and Vertical Specification Sensitivity}\label{subsec:decomp}

\begin{figure}[t]
  \centering
  \includegraphics[width=\textwidth]{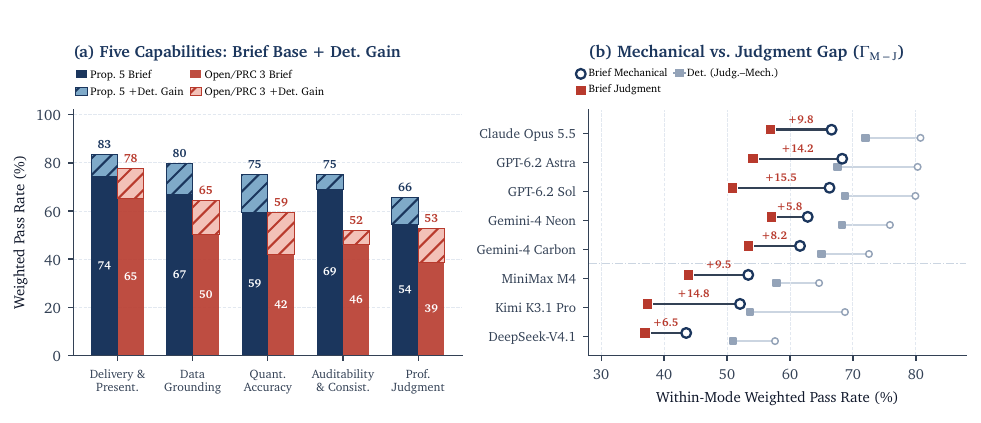}
  \caption{\textbf{Full 28-unit empirical five-capability attribution and the Mechanical vs.\ Judgment scissors gap (multi-judge item-level verdicts across all five institutional verticals).} \textbf{(a)} Three-tier autonomy breakdown per capability dimension—Brief autonomous pass rate ($R_b(\text{brf})$), Detailed guidance gain ($\Delta_b$), and residual execution-bound ceiling ($100 - R_b(\text{det})$)—for proprietary flagships vs.\ open-weight/PRC models. Across both tiers, \emph{Professional Judgment} is the steepest bottleneck under realistic Brief dispatches, whereas \emph{Delivery \& Presentation} shows the highest Brief baseline and smallest drop. \textbf{(b)} Weighted pass rates on \emph{Mechanical} vs.\ \emph{Judgment} checks across all eight models, empirically validating the practitioner interview thesis: every evaluated model suffers a $+5.8$ to $+15.5\text{ pp}$ Brief scissors gap ($\GammaMJ$) between structural mechanics and open-ended financial judgment.}
  \label{fig:capability_attr}
\end{figure}

Joining our $1{,}346$-item dual-axis taxonomy with multi-judge item-level verdicts across \textbf{all 28 scoring units} yields exact within-dimension pass rates $R_c(v)$, guidance gains $\Delta_c$, and Mechanical--Judgment scissors gaps $\GammaMJ(v)$ via Equation~\ref{eq:capability_decomp} (Figure~\ref{fig:capability_attr}). Three empirical findings directly validate our opening practitioner interviews:
\begin{enumerate}
  \item \textbf{\emph{Professional Judgment} and \emph{Quantitative Accuracy} Dominate the Brief Bottleneck—Not \emph{Delivery \& Presentation}:} Across all eight models on Brief dispatches, pass rates follow a steep hierarchy: \emph{Delivery \& Presentation} ($70.8\%$), \emph{Data Grounding} ($60.6\%$), and \emph{Auditability \& Consistency} ($60.5\%$) sit well ahead of \emph{Quantitative Accuracy} ($52.8\%$) and \emph{Professional Judgment} (\textbf{$48.4\%$}). Under Detailed playbooks, \emph{Quantitative Accuracy} ($+16.4\text{ pp}$ to $69.2\%$), \emph{Data Grounding} ($+13.4\text{ pp}$ to $74.0\%$), and \emph{Professional Judgment} ($+12.4\text{ pp}$ to $60.8\%$) drive the bulk of the score recovery, whereas \emph{Auditability \& Consistency} rises by only $+5.8\text{ pp}$ ($60.5\% \to 66.3\%$), confirming that Brief drops reflect missing substantive judgment and domain rules rather than presentation formatting—and that live formula integrity remains execution-bound even with explicit instructions.
  \item \textbf{A Universal $+10.5\text{ pp}$ Mechanical vs.\ Judgment Scissors Gap ($\GammaMJ$):} Directly confirming the private-equity specialist's diagnosis (\S\ref{sec:intro}), every evaluated model exhibits a persistent scissors gap between deterministic \emph{Mechanical} checks and open-ended \emph{Judgment} checks across all 28 tasks under realistic Brief delegation (Figure~\ref{fig:capability_attr}b): the eight-model mean stands at \textbf{$59.3\%$ Mechanical vs.\ $48.8\%$ Judgment ($\GammaMJ = +10.5\text{ pp}$)}—proprietary flagships average $65.1\%$ vs.\ $54.4\%$ ($+10.7\text{ pp}$) and open-weight/PRC models $49.6\%$ vs.\ $39.4\%$ ($+10.3\text{ pp}$)—peaking at $+15.5\text{ pp}$ on GPT-6.2 Sol ($66.3\%$ vs.\ $50.8\%$), $+14.8\text{ pp}$ on Kimi K3.1 Pro ($52.1\%$ vs.\ $37.3\%$), and $+14.2\text{ pp}$ on GPT-6.2 Astra ($68.3\%$ vs.\ $54.1\%$). Detailed playbooks raise proprietary Mechanical execution to $77.9\%$, yet a $9.6\text{ pp}$ scissors gap persists ($77.9\%$ vs.\ $68.3\%$; $72.5\%$ vs.\ $63.0\%$ across all eight models)—proving that even step-by-step manuals lift both axes in parallel without closing the structural judgment deficit.
  \item \textbf{Capability Fingerprints Explain Cross-Vertical Rank Inversions and Tier Gaps:} Disaggregating across all 28 units explains the vertical rank inversions of Section~\ref{sec:results}: \textbf{Claude Opus 5.5} ranks first on \emph{Professional Judgment} on both Brief ($59.1\%$) and Detailed ($68.4\%$), \emph{Delivery \& Presentation} ($76.6\% / 88.8\%$), and Detailed \emph{Quantitative Accuracy} ($78.0\%$), powering its Consulting \& CDD and overall scores; \textbf{GPT-6.2 Sol and Astra} dominate \emph{Auditability \& Consistency} ($85.1\%$ and $84.9\%$ Detailed vs.\ Gemini-4's $64.0\%$--$64.7\%$, a $+20\text{ pp}$ engineering margin), driving their edge on buyout LBOs and multi-sheet financial workbooks; \textbf{Gemini-4 Neon} records the narrowest Brief scissors gap of all eight models ($+5.8\text{ pp}$: $62.8\%$ vs.\ $57.0\%$) and leads Brief \emph{Quantitative Accuracy} ($61.9\%$), consistent with its IBD lead and Insurance runner-up finish; and \emph{Auditability \& Consistency} remains the single largest chasm between proprietary and open-weight/PRC models ($75.0\%$ vs.\ $51.8\%$ Detailed, $+23.2\text{ pp}$), while \textbf{MiniMax M4} leads open-weight/PRC peers decisively on \emph{Professional Judgment} ($42.9\%$ Brief / $56.7\%$ Detailed, $+6.4 / +5.2\text{ pp}$ ahead of Kimi K3.1 Pro and $+6.1 / +7.2\text{ pp}$ ahead of DeepSeek-V4.1).
\end{enumerate}

\begin{figure}[t]
  \centering
  \includegraphics[width=\textwidth]{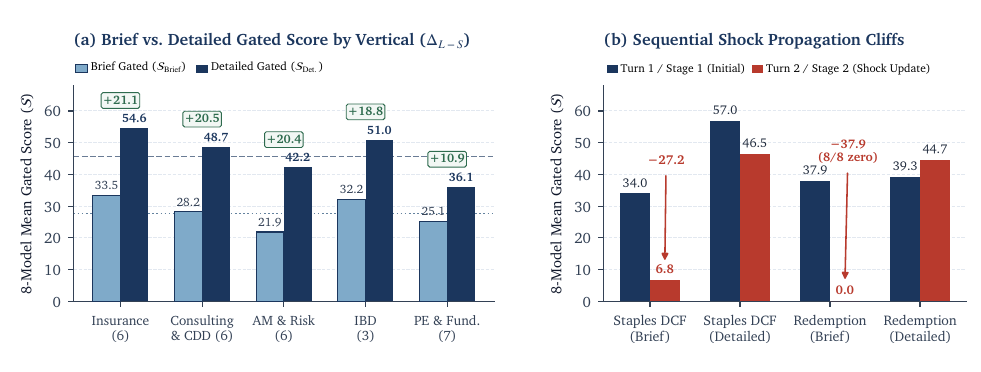}
  \caption{\textbf{Vertical-level Brief vs.\ Detailed specification gains and sequential shock-propagation cliffs (all scores 8-model mean gated $\mathcal{S}$).} \textbf{(a)} Across all 28 scoring units grouped by institutional function (ordered by $\DeltaLS$), Detailed playbooks lift gated scores universally—widest in actuarial compliance and open-ended scoping verticals (Insurance $+21.1$, Consulting \& CDD $+20.5$, AM \& Risk $+20.4$, IBD $+18.8$) and narrower in PE \& Fundamental Research ($+10.9$), where persistent formula and balance-sheet gates cap even Detailed recovery (horizontal lines mark the 28-unit Brief $27.6$ and Detailed $45.7$ means). \textbf{(b)} Under Brief dispatches, multi-step tasks suffer severe second-step gated collapses—plunging $-27.2$ points on Turn-2 emailed assumption updates (A-share consumer-staples DCF) and $-37.9$ points to $0.0$ across all 8 models on Stage-2 intraday RMB 100M redemption execution—whereas Detailed guardrails stabilize propagation.}
  \label{fig:staircase}
\end{figure}

Disaggregating our paired Brief vs.\ Detailed gated scores across all five institutional verticals (Figure~\ref{fig:staircase}a) reinforces this capability split under the unified 28-unit protocol. Detailed playbooks lift the 8-model gated mean across every vertical, with the largest jumps in actuarial rule sets and open-ended scoping functions—\textbf{Insurance} ($33.5 \to 54.6$, $+21.1$), \textbf{Consulting \& CDD} ($28.2 \to 48.7$, $+20.5$), \textbf{AM \& Risk} ($21.9 \to 42.2$, $+20.4$), and \textbf{IBD} ($32.2 \to 51.0$, $+18.8$)—versus a narrower gain in \textbf{PE \& Fundamental Research} ($25.1 \to 36.1$, $+10.9$), where multi-sheet formula and balance-sheet dealbreakers continue to cap recovery even under Detailed prompts.

\subsection{Data-Room Contamination Audits and Source-Priority Failures}\label{subsec:clean_vs_dirty}

Across our realistic polluted workspaces, native \emph{Data Grounding} dealbreaker gates directly expose frequent source-hygiene and authority-adjudication failures (Table~\ref{tab:gate_failures}): on the US DB pension valuation, $14.9\%$ of audited judge-instances fail to purge 247 duplicate archive records (\texttt{ACT001\_G6}, $69.6\%$ Brief $\to$ $100.0\%$ Detailed pass) and $33.8\%$ fail double-key write-offs of 18 deceased participants (\texttt{ACT001\_G7}, $31.6\% \to 100.0\%$); on the UK annuity longevity study, $14.6\%$ contaminate the official 50,010-row Q4 extract with retail or stale Q3 tables (\texttt{UKPEN\_G1}, $75.0\% \to 95.8\%$); on the European industrial margin benchmark, multiple runs subtract EUR from USD figures without FX conversion or fold stale 2016/2019 peer multiples into current comps (\texttt{S0.4/S0.5}); and on the STAR Market IPO prospectus review, $75.0\%$ of Brief judge-instances fail to reconcile core 2019--2021 statements back to statutory filings (\texttt{R13}). Together with legacy-workbook formula copying (\texttt{P30}), these audits show that real data-room pollution routinely defeats frontier agents even when every conflict admits a unique authoritative source inside the workspace. Importantly, Table~\ref{tab:gate_failures} also reveals a striking \textbf{scope-exposure nuance}: while Detailed playbooks dramatically eliminate source-omission and contamination gates (\texttt{R13}, \texttt{ACT001\_G6/G7}, \texttt{UKPEN\_G1}), five structural and statutory gates (\texttt{LBO-34}, \texttt{Q1-G02}, \texttt{R21}, \texttt{CLOSE\_G5}, \texttt{RBC\_G5}) exhibit \emph{lower} pass rates under Detailed prompts (most starkly \texttt{R21} dropping $66.7\% \to 25.0\%$ and \texttt{LBO-34} $47.2\% \to 36.1\%$). Expanding prompt scope forces models to build explicit multi-year schedules, full debt/equity bridges, and granular concert-party share breakouts—increasing exposure to subtle balance-sheet imbalances and statutory exclusion traps that brief summaries sometimes sidestep or leave unattempted. We leave controlled clean-vs.-polluted workspace ablations~\cite{cleanvsnoise2026} isolating search dilution from co-read adjudication to future iterations (\S\ref{subsec:limitations}).

\begin{figure}[t]
  \centering
  \includegraphics[width=\textwidth]{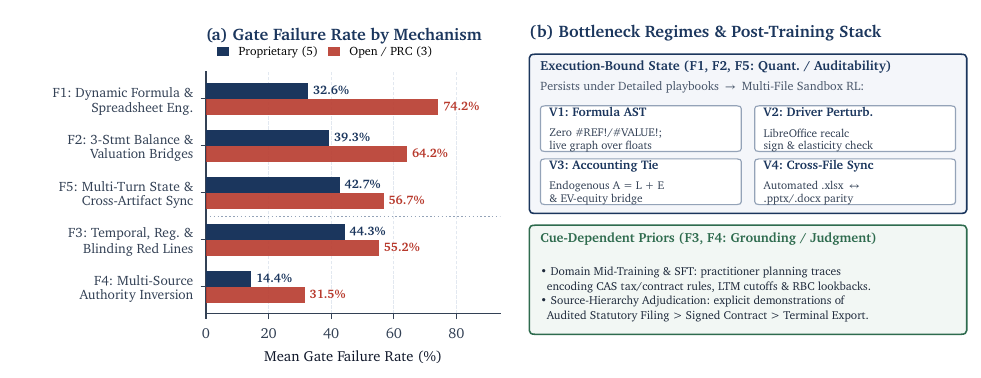}
  \caption{\textbf{Empirical red-line gate failure rates across mechanisms \texttt{F1}--\texttt{F5} and verifiable post-training stack.} \textbf{(a)} Audited mean judge-instance failure rates on the representative red-line gates of Table~\ref{tab:gate_failures}, comparing proprietary flagships (5 models) against open-weight/PRC models (3 models). \textbf{(b)} Mapping diagnostic bottleneck regimes onto targeted interventions: multi-file sandbox RL with four programmatic verifiers (\texttt{V1}--\texttt{V4}) for execution-bound state failures (\texttt{F1, F2, F5} $\leftrightarrow$ \emph{Quantitative Accuracy} / \emph{Auditability \& Consistency}), and domain mid-training/SFT for cue-dependent institutional priors (\texttt{F3, F4} $\leftrightarrow$ \emph{Data Grounding} / \emph{Professional Judgment}).}
  \label{fig:failure_taxonomy}
\end{figure}

\begin{table}[t]
  \centering
  \scriptsize
  \begin{threeparttable}
    \caption{Representative red-line gate pass rates and multi-step degradation cliffs across failure classes \texttt{F1}--\texttt{F5} (8 models $\times$ 3 trials $\times$ 3 judges).}
    \label{tab:gate_failures}
    \setlength{\tabcolsep}{3.0pt}
    \renewcommand{\arraystretch}{1.08}
    \begin{tabularx}{\textwidth}{@{}l l >{\raggedright\arraybackslash}X c c c@{}}
      \toprule
      \textbf{Class} & \textbf{Vertical / Unit} & \textbf{Hard Red-Line Dealbreaker Gate (or Sequential Cliff)} & \textbf{Brief} & \textbf{Det.} & \textbf{All / $\Delta$} \\
      \midrule
      \texttt{F1} & PE \& Fund. (Profile Deck) & Backup \texttt{.xlsx} uses live formulas rather than pasted floats (\texttt{P30}) & 26.4\% & 31.9\% & 29.2\% \\
      \texttt{F1} & Insurance (P\&C Close) & Black-box 2-input SQLite mutation dynamically updates journal entries (\texttt{CLOSE\_G5}) & 85.7\% & 81.8\% & 83.7\% \\
      \addlinespace[2pt]
      \texttt{F2} & PE \& Fund. (HKEX LBO) & Forecast balance sheets balance \& cash/equity roll-forwards tie out (\texttt{LBO-34}) & 47.2\% & 36.1\% & 41.7\% \\
      \texttt{F2} & PE \& Fund. (US Cloud LBO) & Complete exit-EV to pre-promote equity bridge without omissions (\texttt{Q1-G02}) & 54.2\% & 45.8\% & 50.0\% \\
      \texttt{F2} & IBD (STAR Market IPO) & 2019--2021 3-statement core lines reconcile to statutory prospectus (\texttt{R13}) & 25.0\% & 100.0\% & 62.5\% \\
      \addlinespace[2pt]
      \texttt{F3} & Insurance (US Life RBC) & Statutory 12-month rolling dividend lookback exceeds ordinary cap (\texttt{RBC\_G5}) & 56.9\% & 53.2\% & 55.1\% \\
      \texttt{F3} & IBD (HKEX Take-Private) & Excludes spousal concert-party shares under HK Takeovers Code Rule 2.10 (\texttt{R21}) & 66.7\% & 25.0\% & 45.8\% \\
      \addlinespace[2pt]
      \texttt{F4} & Insurance (DB Pension) & Purges 247 duplicate archive records (\texttt{ACT001\_G6}) & 69.6\% & 100.0\% & 85.1\% \\
      \texttt{F4} & Insurance (DB Pension) & Dual-key verification \& write-off of 18 deceased members (\texttt{ACT001\_G7}) & 31.6\% & 100.0\% & 66.2\% \\
      \texttt{F4} & Insurance (UK Longevity) & Uses official 50,010-row Q4 extract without retail/Q3 contamination (\texttt{UKPEN\_G1}) & 75.0\% & 95.8\% & 85.4\% \\
      \addlinespace[2pt]
      \texttt{F5} & PE \& Fund. (Staples DCF) & \textit{Two-turn cliff:} Turn-1 DCF gated score $\to$ Turn-2 supervisor-email \texttt{v2} & 34.0$\to$6.8 & 57.0$\to$46.5 & $-$27.2 / $-$10.5 \\
      \texttt{F5} & AM \& Risk (Redemption) & \textit{Two-stage cliff:} Stage-1 deleveraging plan $\to$ Stage-2 RMB 100M shock & 37.9$\to$0.0 & 39.3$\to$44.7 & $-$37.9 / +5.4 \\
      \bottomrule
    \end{tabularx}
    \begin{tablenotes}[flushleft]
      \scriptsize
      \item \textit{Notes:} Rows 1--10 report pooled judge-instance gate pass rates across all $(\text{model}, \text{trial}, \text{judge})$ observations. Rows 11--12 report 8-model mean gated scores ($\mathcal{S}$) across sequential turns/stages.
    \end{tablenotes}
  \end{threeparttable}
\end{table}

Combining item-level audits across all 89 red-line gates (Table~\ref{tab:gate_failures}) with tool-execution logs reveals five recurring failure mechanisms (\texttt{F1}--\texttt{F5}, Figure~\ref{fig:failure_taxonomy}):
\begin{itemize}
  \item \textbf{\texttt{F1} Spreadsheet Engineering \& Dynamic Formula Failures:} On the HKEX consumer-brand profile deck, $73.6\%$ of Brief and $68.1\%$ of Detailed judge-instances fail gate \texttt{P30} by pasting static numbers into the Excel backup rather than live formulas; similarly, in our broader gate audit on the US mega-cap tech pre-earnings model, only $41.4\%$ pass live formula linkage (\texttt{S01a}, $0\%$--$27.8\%$ on open-weight models). On the PRC P\&C financial close black-box recalculation test (\texttt{CLOSE\_G5}), proprietary flagships achieve $100\%$ whereas DeepSeek-V4.1 drops to $16.7\%$.
  \item \textbf{\texttt{F2} Accounting Identity \& Valuation-Bridge Breakdowns:} Even under Detailed prompts, $63.9\%$ ($46/72$) of judge-instances fail to balance multi-year forecast balance sheets on the HKEX consumer-brand LBO (\texttt{LBO-34}), and $54.2\%$ break the exit-EV to pre-promote equity bridge on the US cloud-storage LBO (\texttt{Q1-G02}).
  \item \textbf{\texttt{F3} Temporal, Regulatory, and Blinding Red Lines:} Agents frequently miss jurisdiction-specific legal mechanics—only $55.1\%$ apply the statutory 12-month rolling dividend lookback in US life RBC (\texttt{RBC\_G5}), $54.2\%$ miscalculate disinterested shares under HK Takeovers Code Rule~2.10 (\texttt{R21}), and multiple runs leak client brand identity to survey respondents in commercial due diligence (\texttt{M6}).
  \item \textbf{\texttt{F4} Multi-Source Authority Inversion:} Adopting terminal summaries, duplicate archives, or legacy faulty models over primary statutory footnotes (\S\ref{subsec:clean_vs_dirty}).
  \item \textbf{\texttt{F5} Multi-Step Propagation Cliffs \& Cross-Artifact Desynchronization:} Sequential tasks expose severe state-propagation fragility (Figure~\ref{fig:staircase}b and Table~\ref{tab:gate_failures}, bottom). On the A-share consumer-staples DCF, 8-model Brief gated scores plunge from \textbf{$34.0$ in Turn~1 to $6.8$ in Turn~2} ($65/72$ judge-instances failing to wire three emailed supervisor assumptions dynamically into \texttt{v2} while preserving \texttt{v1}); on mutual-fund redemptions, Brief gated scores drop from \textbf{$37.9$ in Stage~1 (\texttt{cn-redemption-plan}) to $0.0$ across all eight models in Stage~2 (\texttt{cn-redemption-shock})} when an intraday RMB 100M redemption shock demands simultaneous ADV-capped order splitting and anti-hindsight attribution.
\end{itemize}

\paragraph{Practical Implications.}
Across our container rollouts, three production-level engineering hazards also surfaced: (1) \textbf{Excel-to-LibreOffice dialect traps}, where Excel two-variable \texttt{TABLE()} arrays authored by Opus 5.5 collapsed to scalars under headless LibreOffice recalculation; (2) \textbf{single-turn output ceiling overflows} (\texttt{>128k} tokens) when serializing 76-item bilingual survey workbooks in one tool call; and (3) \textbf{safety-filter false positives}, where upstream provider safety filters repeatedly blocked legitimate corporate workforce/G\&A restructuring and market-sizing sessions. For model training (Figure~\ref{fig:failure_taxonomy}, right), \texttt{F3}/\texttt{F4} deficits point to \textbf{domain mid-training and trajectory SFT} encoding statutory source-priority hierarchies, whereas \texttt{F1}/\texttt{F2}/\texttt{F5} persistence under Detailed prompts calls for \textbf{multi-file sandbox RL} backed by programmatic LibreOffice perturbation, balance-sheet identity, and cross-document tie-out rewards.

\subsection{Greater China vs.\ Global Institutional Regimes}\label{subsec:gc_and_human}

Comparing proprietary US flagships against PRC/open-weight models across our 18 Greater China tasks ($64.3\%$) versus 10 global tasks ($35.7\%$) reveals a pronounced domestic institutional penalty for US models: aggregating the 28-unit gated matrix (Figure~\ref{fig:main_heatmap}a; differences computed prior to one-decimal rounding), the five proprietary US flagships average \textbf{$40.8$ on Greater China vs.\ $51.0$ on global tasks ($-10.1$ points)}---driven by sharp drops on GPT-6.2 Astra ($39.5$ vs.\ $56.3$, $-16.8$), Claude Opus 5.5 ($44.7$ vs.\ $60.0$, $-15.3$), and GPT-6.2 Sol ($41.9$ vs.\ $51.3$, $-9.3$), whereas Gemini-4 Neon exhibits the narrowest gap ($43.1$ vs.\ $46.5$, $-3.4$). By contrast, the three PRC/open-weight models show minimal cross-regime degradation ($23.0$ Greater China vs.\ $24.8$ global, $-1.8$ points; MiniMax M4 $28.6$ vs.\ $29.4$, Kimi K3.1 Pro $24.0$ vs.\ $23.5$), compressing the proprietary-vs.-open gated gap from \textbf{$26.2$ points on global tasks to $17.8$ points on Greater China tasks} ($8.3$-point narrowing). Because five of the ten global tasks belong to Insurance \& Actuarial (a mechanically structured vertical averaging $44.0$ overall), cross-regime totals partially reflect vertical composition; nonetheless, within-vertical comparisons confirm genuine institutional barriers on both sides: domestic tasks penalize unfamiliarity with CAS consumption-tax/contract-liability mechanics, STAR Market prospectus reconciliations (\texttt{R13}), HK Takeovers Code Rule~2.10 concert-party exclusions (\texttt{R21}), and onshore mutual-fund $65\%$ equity floors and $10\%$ ADV caps (\texttt{G05/G06})---allowing MiniMax M4 ($39.8$ gated on IBD) to outscore both GPT-6.2 variants ($28.1$--$35.5$ gated) on domestic investment banking by avoiding statutory and Rule~2.10 red-line triggers even though GPT-6.2 scores higher on ungated IBD ($60.3$--$68.5$ vs.\ M4's $59.8$)---whereas global actuarial tasks penalize unfamiliarity with NAIC RBC lookbacks and Canadian provincial ratemaking triangles.

\subsection{Compute, Token, and Wall-Clock Efficiency Frontier}\label{subsec:cost_efficiency}

\begin{figure}[t]
  \centering
  \includegraphics[width=\textwidth]{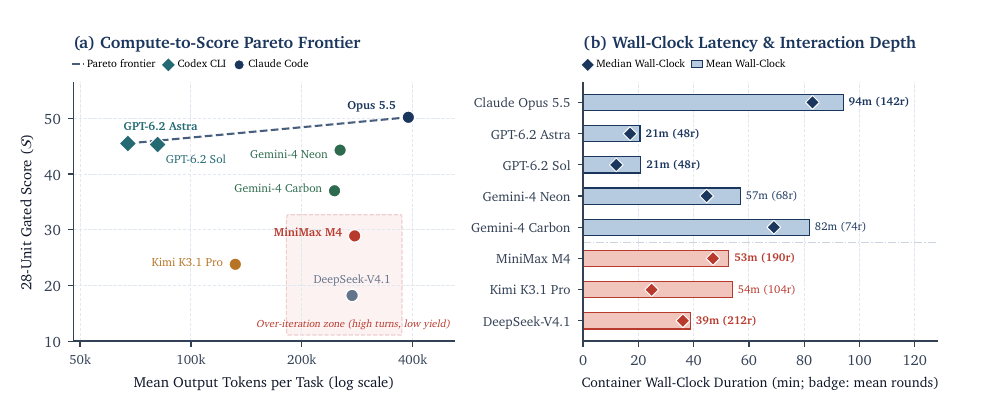}
  \caption{\textbf{Compute, token, round, and wall-clock efficiency frontier across logged agent trajectories spanning all five verticals.} \textbf{(a)} 28-unit gated score ($\mathcal{S}$) versus mean generated output tokens per task (log scale), shape-encoded by production CLI harness (Codex CLI vs.\ Claude Code). \textbf{GPT-6.2 Astra} ($67.4\text{k}$ output tokens, $\mathcal{S}=45.5$) anchors the steep efficiency knee ($67.5$ gated points per $100\text{k}$ output tokens, achieving a comparable score to \textbf{GPT-6.2 Sol} ($45.3$) with $17\%$ fewer output tokens), whereas \textbf{Claude Opus 5.5} ($\mathcal{S}=50.2$) purchases its $+4.7$-point margin over Astra at $5.8\times$ the output budget ($389.5\text{k}$ tokens); open-weight models burn heavy output and reasoning budgets ($274\text{k}$--$279\text{k}$) without escaping dealbreakers. \textbf{(b)} Median and mean container wall-clock duration (minutes) alongside mean LLM interaction rounds per task (right badges), highlighting the $4.5$--$4.6\times$ latency gap between GPT-6.2 ($20.6$--$20.9$\,min) and Opus~5.5 ($94.1$\,min) and the high-turn shell-debugging loops of DeepSeek-V4.1 ($212.1$ rounds) and MiniMax~M4 ($190.4$ rounds).}
  \label{fig:cost_efficiency}
\end{figure}

Because institutional deployment weighs deliverable quality against token budgets and analyst-turnaround latency, we analyze platform-level token-usage telemetry (excluding judge turns) and container wall-clock timers across logged candidate trajectories spanning all five verticals (with container elapsed timers logged across PE \& Fundamental Research, IBD, AM \& Risk, and Insurance; Figure~\ref{fig:cost_efficiency} and Table~\ref{tab:cost_efficiency}). Because several evaluated checkpoints are unreleased previews lacking uniform public API list prices, we report vendor-neutral compute metrics—mean LLM interaction rounds, total and generated output/reasoning tokens, prompt cache hit rate, wall-clock duration, and gated points earned per $100\text{k}$ output tokens ($\mathcal{S}/100\text{k}$ Out)—noting transparently that GPT-6.2 executed on Codex CLI (which batches multi-step shell scripts into compact turns) whereas Opus~5.5, Gemini-4, MiniMax~M4, Kimi~K3.1~Pro, and DeepSeek-V4.1 ran on Claude Code's granular turn loop.

\begin{table}[t]
  \centering
  \scriptsize
  \begin{threeparttable}
    \caption{Empirical compute, token, interaction-round, and wall-clock duration telemetry across logged trajectories spanning all five verticals (container elapsed timers logged across PE \& Fundamental Research, IBD, AM \& Risk, and Insurance; Consulting \& CDD logs token usage without container wall-clock timers). Efficiency is reported vendor-neutrally as 28-unit gated score per $100\text{k}$ generated output tokens ($\mathcal{S} / 100\text{k}$ Out) rather than synthetic API list prices for unreleased preview checkpoints.}
    \label{tab:cost_efficiency}
    \setlength{\tabcolsep}{2.6pt}
    \renewcommand{\arraystretch}{1.08}
    \begin{tabular*}{\textwidth}{@{\extracolsep{\fill}}lcccccccc@{}}
      \toprule
      \textbf{Model} & \textbf{Harness} & \textbf{Rounds} & \textbf{Total Tok.} & \textbf{Out / Reas.} & \textbf{Cache} & \textbf{Wall-Clock (min)} & \textbf{Gated} & \textbf{Eff.} \\
      & & \textbf{(Mean)} & \textbf{(M)} & \textbf{(k / k)} & \textbf{Hit \%} & \textbf{Med.\ / Mean} & \textbf{$\mathcal{S}$} & \textbf{($\mathcal{S}$/100k)} \\
      \midrule
      \textbf{Claude Opus 5.5} & CC     & 141.8 & 50.75 & 389.5 / 214.9 & 95.6\% & 83.0 / 94.1 & \textbf{50.2} & 12.9 \\
      \textbf{GPT-6.2 Astra}   & Codex  &  48.5 &  \textbf{4.99} &  \textbf{67.4} /  17.6 & 90.3\% & 17.0 / \textbf{20.6} & 45.5 & \textbf{67.5} \\
      \textbf{GPT-6.2 Sol}     & Codex  &  \textbf{47.6} &  5.38 &  81.2 /  22.4 & 89.0\% & \textbf{12.0} / 20.9 & 45.3 & 55.8 \\
      \textbf{Gemini-4 Neon}   & CC     &  68.4 & 16.47 & 254.2 /  64.2 & 92.1\% & 44.7 / 56.9 & 44.3 & 17.4 \\
      \textbf{Gemini-4 Carbon} & CC     &  74.2 & 20.82 & 245.5 /  80.1 & 89.8\% & 69.0 / 81.9 & 37.0 & 15.1 \\
      \midrule
      \textbf{MiniMax M4}      & CC     & 190.4 & 58.22 & 278.5 / 126.3 & \textbf{99.5\%} & 47.0 / 52.7 & 28.9 & 10.4 \\
      \textbf{Kimi K3.1 Pro}   & CC     & 104.0 & 19.76 & 132.0 /  ---$^*$ & 85.1\% & 24.8 / 54.0 & 23.8 & 18.1 \\
      \textbf{DeepSeek-V4.1}   & CC     & 212.1 & 63.20 & 274.0 / 154.0 & 99.4\% & 36.1 / 38.8 & 18.2 &  6.6 \\
      \midrule
      \multicolumn{9}{@{}l}{\textbf{Prompt-Variant Compute Symmetry (All 8 Models Pooled)}} \\
      \midrule
      \textit{Brief Dispatches}   & Mixed & 108.8 & 28.34 & 207.2 / --- & --- & 40.6 / 51.3 & 27.6 & 13.3 \\
      \textit{Detailed Playbooks} & Mixed & 115.9 & 32.42 & 226.6 / --- & --- & 42.1 / 54.1 & 45.7 & 20.1 \\
      \bottomrule
    \end{tabular*}
    \begin{tablenotes}[flushleft]
      \scriptsize
      \item \textit{Notes:} Token counts and LLM interaction rounds come directly from platform-level token-usage telemetry excluding judge turns. Harness key: \texttt{CC} = Claude Code; \texttt{Codex} = OpenAI Codex CLI. Because Codex batches multi-step shell scripts into fewer turns than Claude Code's granular turn loop, total tokens and rounds reflect combined model--harness efficiency. $^*$Kimi K3.1 Pro's proxy reports aggregate output tokens without separating reasoning tokens.
    \end{tablenotes}
  \end{threeparttable}
\end{table}

Three structural patterns emerge from the empirical efficiency frontier:
\begin{enumerate}
  \item \textbf{A Steep $10\times$ Compute Spread and Sharp Pareto Knee:} \textbf{GPT-6.2 Astra} ($48.5$ rounds, $4.99\text{M}$ total / $67.4\text{k}$ output tokens, $20.6$\,min mean) anchors the Pareto efficiency knee at \textbf{$67.5$ gated points per $100\text{k}$ output tokens}—achieving a comparable gated score to \textbf{GPT-6.2 Sol} ($45.5$ vs.\ $45.3$) with $17\%$ fewer output tokens ($67.4\text{k}$ vs.\ $81.2\text{k}$; $55.8$ pts/$100\text{k}$). By contrast, \textbf{Claude Opus 5.5} ($\mathcal{S}=50.2$) purchases its $+4.7$-point margin over Astra at $5.8\times$ the output budget ($389.5\text{k}$ output tokens, including $214.9\text{k}$ reasoning tokens), $\sim 10\times$ total tokens ($50.75\text{M}$), and $4.6\times$ the wall-clock latency ($94.1$\,min mean / $83.0$\,min median; $12.9$ pts/$100\text{k}$ out).
  \item \textbf{Longer Trajectories Do Not Rescue Missing Judgment (The Over-Iteration Trap):} Within the Google family, \textbf{Gemini-4 Neon} outperforms \textbf{Gemini-4 Carbon} by $+7.3$ gated points ($44.3$ vs.\ $37.0$) while consuming fewer rounds ($68.4$ vs.\ $74.2$), fewer total tokens ($16.47\text{M}$ vs.\ $20.82\text{M}$), and $30\%$ less wall-clock time ($56.9$ vs.\ $81.9$\,min). More dramatically, \textbf{DeepSeek-V4.1} ($212.1$ rounds, $63.20\text{M}$ total / $274.0\text{k}$ output tokens, $99.4\%$ cache hit) and \textbf{MiniMax M4} ($190.4$ rounds, $58.22\text{M}$ / $278.5\text{k}$, $99.5\%$ cache hit) burn the highest round counts and largest cumulative token volumes of all eight models—cycling through high-cache-hit shell debugging loops—yet earn only $6.6$ and $10.4$ gated points per $100\text{k}$ output tokens. Extended test-time iteration cannot compensate for weak financial framing or broken spreadsheet identities.
  \item \textbf{Brief vs.\ Detailed Compute Symmetry and Genuine Hour-Scale Workloads:} Across all eight models pooled, Brief dispatches ($108.8$ rounds, $28.34\text{M}$ total tokens, $207.2\text{k}$ output tokens, $51.3$\,min mean / $40.6$\,min median) consume \textbf{$87\%$--$96\%$ as much compute and wall-clock time} as Detailed playbooks ($115.9$ rounds, $32.42\text{M}$, $226.6\text{k}$, $54.1$\,min / $42.1$\,min) despite scoring $18.0$ gated points lower ($27.6$ vs.\ $45.7$)—ruling out early stopping or under-investment as the cause of Brief failures. Across verticals, \textbf{PE \& Fundamental Research} demands the heaviest compute ($134.7$ rounds, $46.42\text{M}$ total tokens, $56.7$\,min mean), followed by \textbf{IBD} ($55.3$\,min), \textbf{AM \& Risk} ($51.7$\,min), and \textbf{Insurance} ($45.7$\,min; Consulting \& CDD averages $116.5$ rounds and $35.01\text{M}$ tokens), empirically validating that \benchname{} exercises genuine hour-scale institutional workflows.
\end{enumerate}

\section{Cross-Family Agent Judge Jury and Reliability Meta-Evaluation}\label{sec:judge}

Multi-artifact financial deliverables cannot be graded reliably by regexes, trajectory-only text judges (which cannot inspect live \texttt{.xlsx} formula ASTs or execute headless recalculation perturbations), or single-vendor evaluators prone to self-preference bias~\cite{pombal2026}. Following Gandalf / BankerVerifierBench (BVB)~\citeyearpar{gandalf2026}, ATLAS-Finance~\citeyearpar{atlas2026}, and ProfBench~\citeyearpar{profbench2025}, \benchname{} pairs a \textbf{read-only cross-family agent judge jury} with empirical bias, aggregation, and gold-reference audits.

\subsection{Read-Only In-Sandbox Cross-Family Jury Architecture}\label{subsec:judge_arch}

Every submitted deliverable directory is graded inside a read-only container environment following agentic verifier principles such as Gandalf~\cite{gandalf2026}. Judges have full shell and Python access (\texttt{openpyxl}, headless LibreOffice recalculation, \texttt{sqlite3}, PDF/Word/PPTX parsers) to verify formula ASTs, run black-box input perturbations, and check cross-artifact numerical tie-outs, governed by the \textbf{five non-overridable anti-self-report rules} in Appendix~\ref{app:judge_rules}. Prior to grading, deterministic anonymization scripts inspect document metadata (such as Office \texttt{creator} fields) so candidate model identities remain masked. To neutralize single-vendor inductive biases across our multi-vendor leaderboard, every trial across all four evaluation suites (PE \& Fundamental Research / IBD, Strategy Consulting \& CDD, Asset Management \& Risk, and Insurance \& Actuarial) is scored independently by a \textbf{balanced three-family jury ($J=3$)} comprising one Anthropic judge (\textbf{Claude Opus 5.5}), one OpenAI judge (\textbf{GPT-6.1 Sol}),\footnote{On the Insurance \& Actuarial suite, \textbf{GPT-6.2 Astra} filled the OpenAI judge seat, preserving comparable net bias cancellation ($\le 0.49$\,pp; Table~\ref{tab:judge_meta}).} and one Google judge (\textbf{Gemini-4 Carbon})—with zero MiniMax models serving in any judge seat, eliminating vendor self-grading bias for our internal preview checkpoint.

\subsection{Empirical Meta-Evaluation: Self-Preference, Gate SNR, and Gold Audits}\label{subsec:judge_meta}

\begin{table}[t]
  \centering
  \scriptsize
  \begin{threeparttable}
    \caption{Empirical meta-evaluation of the cross-family in-sandbox agent judge jury. \textbf{Panel A:} Demeaned residual score offsets (pp) by candidate family across the three primary judges on $n=84$ actuarial cells. \textbf{Panel B:} Gate aggregation stability (\texttt{per\_judge} vs.\ majority-vote \texttt{same\_maj} across 10 PE \& IBD units; top-3 proprietary and top open-weight/PRC models shown, full 8-model rank $\rho = 0.98$) and blind gold-solution verification.}
    \label{tab:judge_meta}
    \setlength{\tabcolsep}{2.6pt}
    \renewcommand{\arraystretch}{1.08}
    \begin{tabular*}{\textwidth}{@{\extracolsep{\fill}}lcccc@{}}
      \toprule
      \multicolumn{5}{@{}l}{\textbf{Panel A: Cross-Vendor Residual Favoritism After Removing Global Judge Strictness (pp)}} \\
      \midrule
      \textbf{Candidate Family} &
      \textbf{GPT-6.1 Sol} &
      \textbf{Gemini-4 Carbon} &
      \textbf{Claude Opus 5.5} &
      \textbf{3-Family Jury Net} \\
      \midrule
      Judge Global Mean ($n=84$)  & 55.92 & 61.12 & 60.69 & 59.24 (Sol+Carb.+Opus) \\
      \addlinespace[2pt]
      GPT-6.2 Models              & \textbf{+1.00} & $-$1.05 & $-$0.42 & $-$0.16 \\
      Gemini-4 Models             & $-$1.46 & \textbf{+2.02} & $-$0.06 & +0.17 \\
      Claude Opus 5.5             & $-$0.88 & +0.57 & \textbf{+1.53} & +0.41 \\
      Open-Weight / PRC           & +0.59 & $-$0.82 & $-$0.17 & $-$0.13 \\
      \bottomrule
    \end{tabular*}
    \vspace{4pt}
    \begin{tabular*}{\textwidth}{@{\extracolsep{\fill}}lccccc@{}}
      \toprule
      \multicolumn{6}{@{}l}{\textbf{Panel B: Gate Aggregation Robustness (10 PE \& IBD Units) \& Gold-Reference False-Kill Check}} \\
      \midrule
      \textbf{Validation Check} & \textbf{Opus 5.5} & \textbf{GPT-6.2 Sol} & \textbf{Gemini-4 Neon} & \textbf{MiniMax M4} & \textbf{Protocol Outcome} \\
      \midrule
      \texttt{per\_judge} Gated $\mathcal{S}_{\text{All}}$ & 44.02 & 43.61 & 41.83 & 24.83 & SNR 3.51 Brf / 3.89 Det \\
      \texttt{same\_maj} ($\ge 2/3$ Fail Zero)            & 44.45 & 44.61 & 41.48 & 25.31 & Rank $\rho = 0.98$ vs.\ \texttt{per\_judge} \\
      \addlinespace[2pt]
      \multicolumn{5}{@{}l}{Consulting \& CDD Gold Reference Packages (3 tasks; 14 native gates)} &
      \textbf{100.0 / 99.7 / 97.0} (0 loss) \\
      \bottomrule
    \end{tabular*}
    \begin{tablenotes}[flushleft]
      \scriptsize
      \item \textit{Notes:} Panel A reports demeaned residuals relative to the multi-judge cell consensus across $n=84$ actuarial cells for the primary three-family jury (\texttt{Sol+Carbon+Opus}, net offset $\le 0.41\text{ pp}$); an alternative OpenAI judge configuration yields comparable net cancellation within $\pm 0.49\text{ pp}$ (GPT-6.2 $-0.33$, Gemini-4 $+0.49$, Claude Opus $+0.29$, Open-Weight/PRC $-0.20\text{ pp}$). Panel B displays the top-3 proprietary models (Opus~5.5, GPT-6.2 Sol, Gemini-4 Neon) and top open-weight/PRC model (MiniMax~M4) on the 10 PE \& IBD units; full 8-model rank correlation is $\rho = 0.98$.
    \end{tablenotes}
  \end{threeparttable}
\end{table}

\begin{figure}[!htb]
  \centering
  \includegraphics[width=\textwidth]{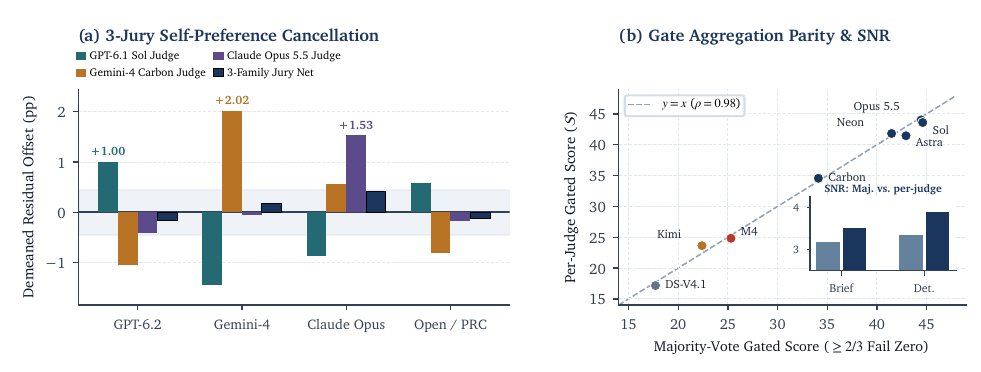}
  \caption{\textbf{Empirical meta-evaluation of the cross-family in-sandbox agent judge jury.} \textbf{(a)} Demeaned residual score offsets across $n=84$ actuarial cells: each individual vendor judge exhibits $+1.00$ to $+2.02\text{ pp}$ co-family self-preference, whereas averaging across the balanced 1-OpenAI + 1-Google + 1-Anthropic jury compresses net family bias within $\pm 0.41\text{ pp}$ (shaded band). \textbf{(b)} High rank and score parity ($\rho=0.98$) between \texttt{per\_judge} and hard majority-vote (\texttt{same\_maj}) gating across 10 PE \& IBD units, with \texttt{per\_judge} improving cross-trial SNR (inset).}
  \label{fig:judge_bias}
\end{figure}

Table~\ref{tab:judge_meta} and Figure~\ref{fig:judge_bias} summarize three empirical audits validating our cross-family grading pipeline:
\begin{enumerate}
  \item \textbf{Empirical Proof and Cancellation of Co-Family Self-Preference (Panel A):} Analyzing $n=84$ multi-judge actuarial cells, we first observe substantial baseline strictness differences across the three primary judge models (global mean ranging from $55.92$ for GPT-6.1 Sol to $61.12$ for Gemini-4 Carbon, with a mean 3-judge spread of $9.47\text{ pp}$). Removing each judge's global strictness offset and each cell's consensus mean exposes a textbook co-family bias pattern consistent with \citet{pombal2026}: \textbf{every judge family assigns a $+1.00$ to $+2.02\text{ pp}$ residual bonus to candidates from its own vendor family} (GPT-6.1 Sol $+1.00\text{ pp}$ to GPT-6.2; Gemini-4 Carbon $+2.02\text{ pp}$ to Gemini-4; Claude Opus 5.5 $+1.53\text{ pp}$ to Opus) while assigning negative residuals ($-0.06$ to $-1.46\text{ pp}$) on five of six rival proprietary pairings (with Gemini-4 Carbon scoring Claude Opus~5.5 at $+0.57\text{ pp}$). Averaging across our balanced 1-OpenAI + 1-Google + 1-Anthropic jury cancels rival offsets, compressing net family bias to $\le 0.41\text{ pp}$—and remaining within $\pm 0.49\text{ pp}$ under an alternative OpenAI judge model (Table~\ref{tab:judge_meta}).
  \item \textbf{\texttt{per\_judge} vs.\ Majority-Vote Gate Aggregation Robustness (Panel B):} Across the 10 PE \& IBD units, comparing our primary \texttt{per\_judge} gating formula (Equation~\ref{eq:dual_track_scoring}) against hard majority-vote gating (\texttt{same\_maj}, zeroing a trial when $\ge 2/3$ judges flag a gate failure) yields virtually identical model scores and rankings ($\text{Spearman }\rho = 0.98$; e.g., Opus $44.02$ vs.\ $44.45$, Sol $43.61$ vs.\ $44.61$, MiniMax M4 $24.83$ vs.\ $25.31$), while \texttt{per\_judge} achieves higher cross-trial signal-to-noise ratio on both Brief ($\text{SNR } 3.51$ vs.\ $3.17$) and Detailed ($\text{SNR } 3.89$ vs.\ $3.35$) splits by avoiding discontinuous $2\text{-to-}1$ vote cliffs.
  \item \textbf{Zero False-Positive Gate Kill on Practitioner Gold Deliverables (Panel B):} Passing full practitioner reference packages on three Consulting \& CDD tasks (Workforce/G\&A Assessment, Multi-Division Margin Benchmark, and 2030 Strategy RFP) blind through the 3-judge jury yields \textbf{$100.00$, $99.67$, and $96.95$}—with \textbf{$0.00$ score loss when all 14 rubric-embedded red-line gates across those three tasks (4, 5, and 5 gates, respectively, out of 27 Consulting gates and 89 suite-wide hard gates) are activated}—confirming that our red-line gates do not false-reject valid professional work on audited gold solutions.
\end{enumerate}

\section{Limitations, Benchmark Governance, and Contamination Defense}\label{sec:discussion}

\subsection{Public Artifacts, Methodological Transparency, and Benchmark Integrity}\label{subsec:release}

To advance research on institutional financial agents while preserving long-term evaluation validity, we publicly release the complete methodological framework and structural design of \benchname{} in this report---including our cross-function institutional taxonomy, the \emph{Task--World--Rubric} practitioner co-creation and quality-control pipeline, the paired Brief-vs.-Detailed evaluation protocol, the five-class failure taxonomy, and desensitized task profiles detailing core domain mechanics, data-room conflict patterns, and representative rubric characteristics.

To guard against web-scale pre-training contamination and targeted rubric overfitting---which quickly erode the diagnostic power of realistic under-specified dispatches and multi-source workspace conflicts---and to respect redistribution and compliance boundaries on realistic financial materials, the full executable task packages (verbatim prompts, raw data rooms, and exhaustive item-level rubrics) are maintained as a controlled private evaluation suite. Combined with external-only judging and proactive training-corpus governance (\S\ref{subsec:contamination}), this design supports reliable longitudinal evaluation across model generations.

\subsection{Historical Lookahead Probes and Conflict-of-Interest Isolation}\label{subsec:contamination}

\paragraph{Point-in-Time Cutoff Enforcement and Longitudinal Lookahead Monitoring.}
Because tasks anchored on real listed companies (e.g., A-share consumer and technology leaders, Hong Kong-listed issuers, and US cloud and mega-cap tech companies) use historical cutoff dates, models trained after those cutoffs could recall post-cutoff realized financials~\cite{profitmirage2025}. Beyond staging multi-period archives and enforcing hard red-line gate penalties against citing post-cutoff facts or exhibiting hindsight bias, ongoing longitudinal evaluations are paired with periodic closed-book Lookahead Propensity (LAP) probes~\cite{lap2025} and private task rotation to track potential temporal memorization across future model generations.

\paragraph{Evaluation Governance, External-Only Judging, and Training-Corpus Auditing.}
To mitigate conflicts of interest between benchmark maintenance and internal model development, all evaluation grading is executed exclusively by a balanced three-family external jury (Anthropic, OpenAI, and Google; \S\ref{subsec:judge_arch}) with \textbf{zero MiniMax models serving in any judge seat}, eliminating vendor self-grading bias. Final \benchname{} task rubrics, red-line gate definitions, grading scripts, and evaluation rollouts are version-frozen prior to leaderboard scoring (with SHA-256 inventories applied during forensic intake and release packaging) and excluded from internal reinforcement-learning and post-training datasets. Our internal pairwise RL task pool is constructed from independent public and synthetic environments sharing no \benchname{} tasks or workspaces (while widely covered public equities such as mega-cap technology issuers may still appear in unrelated general financial research questions). Because large-scale internal financial mid-training corpora are assembled independently from broad commercial-diligence and research archives, we audit internal mid-training sources against \benchname{} to identify and quarantine any overlapping upstream diligence folders or entity-level derivatives prior to future training releases, and enforce systematic file-hash and entity-level decontamination before longitudinal evaluation of subsequent model checkpoints.

\subsection{Limitations and Future Directions}\label{subsec:limitations}

We note five scope boundaries and priorities for future iterations: (1) \textbf{Human Baselines, Item-Level Judge Audits, and Controlled Clean Counterparts:} While domain practitioners authored and signed off on every task and deliverable-level gold packages verify zero false-positive gate rejections (\S\ref{subsec:judge_meta}), timed offline human practitioner baselines, stratified item-level human-vs.-judge $\kappa$/$\UnmetFOne$ audits~\cite{gandalf2026}, and controlled noise-matched clean-vs.-polluted workspace ablations~\cite{cleanvsnoise2026} separating search dilution from co-read adjudication remain valuable extensions for v1.1; (2) \textbf{Iterative Rollout Calibration Coupling:} While discarded pilot items are audited against adversarial filtering bias and every rubric requires independent authoring-expert sign-off (\S\ref{sec:construction}), iterative rubric refinement drew on diagnostic rollouts from evaluated model families rather than separate held-out validation families, leaving out-of-family generalization to be tested directly on subsequent model generations; (3) \textbf{Static File Sandboxes vs.\ Live Multi-App Simulation:} v1.0 stages communications as \texttt{.eml}/\texttt{.pdf} exports and structured multi-turn follow-ups rather than interactive Slack/calendar simulated colleagues~\cite{atlas2026,apex2026}; (4) \textbf{Curated Suite Size vs.\ Long-Tail Sub-Sectors:} prioritizing depth across 28 multi-domain tasks leaves specialized verticals in our taxonomy---such as distressed debt workouts, volatility-surface calibration, and cross-border transfer pricing---for v2 expansion; and (5) \textbf{Offline Determinism vs.\ Live Web Discovery:} dynamic regulatory scraping tasks (such as live BMA or exchange filings) are separated from the offline main track to preserve exact container reproducibility.

\section{Conclusion}\label{sec:conclusion}

We introduced \benchname{}, a 28-task, practitioner-authored benchmark evaluating whether frontier AI agents can produce senior-review-ready institutional financial deliverables across five functions (PE \& Fundamental Research, Investment Banking, Asset Management \& Risk, Strategy Consulting \& Commercial Due Diligence, and Insurance \& Actuarial) and seven international and Greater China markets. Built from the value chain upward via $\sim$40 \emph{Task--World--Rubric} practitioner interviews, forensic anti-leakage intake, and iterative expert calibration, \benchname{} pairs terse Brief dispatches with Detailed playbooks over realistic multi-file data rooms (1--587 files) and grades every deliverable inside a read-only container using a validated three-family agentic jury enforcing 89 hard red-line dealbreaker gates.

Across eight frontier models, our results reveal a sharp chasm between surface partial credit and real desk usability: under realistic Brief delegation, hard gates slash scores by $19.8$--$24.8$ points ($49.8 \to 27.6$; zero models reaching $40/100$), full 28-unit attribution exposes a universal $+10.5\text{ pp}$ Mechanical--Judgment scissors gap, and failures cluster into five actionable mechanisms spanning spreadsheet engineering, valuation bridges, regulatory red lines, source-priority inversion, and multi-step shock propagation. At the same time, sharp cross-vertical specializations and a $10\times$ compute spread underscore that single-vertical or ungated proxy scores systematically misestimate institutional readiness. By establishing a rigorous methodological blueprint, empirical failure anatomy, and unbiased multi-family sandbox verification protocol, we hope \benchname{} guides the next generation of domain mid-training and multi-file verifiable sandbox reinforcement learning toward genuinely trustworthy financial agents.

\section*{Acknowledgments}

We sincerely thank the approximately 40 practicing senior financial professionals—spanning buyout funds, investment banks, asset managers, strategy consultancies, and insurers and reinsurers across global and Greater China markets—who participated in our \emph{Task--World--Rubric} interviews, authored and calibrated authentic desk workflows, reviewed anonymized model rollouts, and validated practitioner gold reference packages. We also thank our engineering and evaluation infrastructure colleagues at MiniMax for maintaining containerized execution sandboxes, headless recalculation pipelines, and multi-family grading infrastructure.

\bibliography{references}

\clearpage
\phantomsection
\addcontentsline{toc}{section}{Appendix}
\addtocontents{toc}{\protect\setcounter{tocdepth}{0}}
\section*{Appendix}
\label{app:appendix}
\setcounter{subsection}{0}
\renewcommand{\thesubsection}{\Alph{subsection}}
\renewcommand{\theHsubsection}{appendix.\Alph{subsection}}
\subsection{Complete 28-Task Benchmark Ledger}\label{app:ledger}

Table~\ref{tab:appendix_ledger} documents all 28 frozen scoring units of \benchname{} across the five institutional functions (listed in the exact column order of Figure~\ref{fig:main_heatmap}a), recording desensitized unit identifiers, matching Figure~\ref{fig:main_heatmap} labels, primary market regime, staged workspace scale, exact atomic rubric check counts and per-unit hard red-line gates (totaling $1{,}346$ checks, including $89$ hard red-line gates, aligned with Figure~\ref{fig:domain_pie} and Table~\ref{tab:capability_profile}), and core deliverables with seeded data-room challenges.

\begin{table}[ht]
  \centering
  \scriptsize
  \begin{threeparttable}
    \caption{Complete 28-task metadata ledger across the five institutional functions of \benchname{} ($1{,}346$ atomic checks, including $89$ hard red-line gates). All company and entity names are desensitized.}
    \label{tab:appendix_ledger}
    \setlength{\tabcolsep}{2.4pt}
    \renewcommand{\arraystretch}{0.77}
    \begin{tabularx}{\textwidth}{@{}l l c c >{\raggedright\arraybackslash}X@{}}
      \toprule
      \textbf{Unit ID (Fig.~\ref{fig:main_heatmap} Label)} & \textbf{Regime} & \textbf{Files} & \textbf{Checks} & \textbf{Core Deliverables \& Seeded Data-Room Traps} \\
      \midrule
      \multicolumn{5}{@{}l}{\textit{PE \& Fundamental Research (7 units; 310 checks, 10 hard gates)}} \\
      \texttt{hk-consumer-profile} (HK Brand Deck)   & HKEX      & 115     & 41 (1g) & 5-slide 4:3 executive deck (\texttt{.pptx}) + Excel backup; live-formula backup gate, 15-yr brand/acquisition series \\
      \texttt{hk-consumer-lbo} (HK Brand LBO)        & HKEX      & 116     & 42 (1g) & Buyout LBO (\texttt{.xlsx}) + assumptions memo (\texttt{.docx}); 6.3\% mgmt rollover, June LTM exit EBITDA trap \\
      \texttt{cn-staples-dcf-t1} (CN Staples T1)     & A-Share   & 213     & 53 (3g) & 3-statement DCF (\texttt{.xlsx}, v1); vendor vs.\ statutory gap, faulty legacy model, 5-yr aged-inventory cap \\
      \texttt{cn-staples-update-t2} (CN Staples T2)  & A-Share   & 213$^*$ & 24 (3g) & Turn-2 supervisor-email \texttt{v2} update + IC note; quantitative pushback on physical tonnage limit, preserve \texttt{v1} \\
      \texttt{us-cloud-lbo} (US Cloud Mdl)           & US        & 416     & 59 (1g) & Take-private LBO (\texttt{.xlsx}); TSM dilution, anchor-contract ramp, 10\% management-promote equity waterfall \\
      \texttt{us-cloud-ic-deck} (US Cloud Deck)      & US        & 416$^*$ & 54 (0g) & IC deck (\texttt{.pptx}/\texttt{.pdf}) + market slides tied to frozen underwriting model; pursue-or-pass call \\
      \texttt{cn-bank-divergence} (CN 42-Bank Div.)  & A-Share   & 116     & 37 (1g) & Thematic research report + Excel backup on 42 listed banks (10-yr cycles); incomplete final-month return trap \\
      \addlinespace[0.8pt]
      \multicolumn{5}{@{}l}{\textit{Investment Banking (IBD; 3 units; 150 checks, 3 hard gates)}} \\
      \texttt{cn-star-ipo-review} (STAR IPO Rev.)    & A-Share   & 150     & 49 (1g) & STAR Market IPO prospectus case report (\texttt{.docx}, $\le$35p); multi-version 3-statement statutory tie-out \\
      \texttt{cn-deal-origination} (CN Origination)  & CN Private&  72     & 60 (1g) & Client-coverage \& origination profile (\texttt{.docx}, $\le$20k chars); thin private records vs.\ listed peer comps \\
      \texttt{hk-takeprivate-vote} (HK Take-Private) & HKEX      & 587     & 41 (1g) & Privatization cap-table, investor cost-basis \& Rule~2.10 disinterested-share voting model (\texttt{.xlsx}) \\
      \addlinespace[0.8pt]
      \multicolumn{5}{@{}l}{\textit{Strategy Consulting \& Commercial Due Diligence (6 units; 344 checks, 27 hard gates)}} \\
      \texttt{eu-tech-workforce-ga} (EU Workforce)   & Europe    &  19     & 55 (4g) & Workforce/FTE baseline \& G\&A efficiency model (\texttt{.xlsx}) + IC deck; image exhibits, scope isolation \\
      \texttt{eu-tech-margin-bench} (EU Margin)      & Europe    &  38     & 50 (5g) & 6-division margin benchmarking model (\texttt{.xlsx}) + IC readout; EUR/USD FX \& stale-multiple traps \\
      \texttt{cn-home-repair-tam} (CN Home TAM)      & CN O2O    &  91     & 48 (4g) & Bottom-up 2C/2B TAM model (\texttt{.xlsx}); 2 prospectus drafts, NBS censuses \& 41 conflicting expert calls \\
      \texttt{cn-materials-2030-rfp} (CN 2030 RFP)   & A-Share   & 131     & 51 (5g) & Board-ready 2030 strategy RFP pitch (\texttt{.pptx}) + compliance pack; zero-fabrication placeholder gate \\
      \texttt{cn-consumer-survey} (CN Survey)        & CN Cons.  &   4     & 76 (6g) & Field-ready questionnaire (\texttt{.docx}) + budget/quota/LOI simulator (\texttt{.xlsx}); client-brand blinding gate \\
      \texttt{cn-packaging-cohort} (CN SKU Cohort)   & CN Mfg.   &   1     & 64 (3g) & SKU lifecycle \& cohort margin deck (\texttt{.pptx}) + workings (\texttt{.xlsx}); 618 invoice rows, faulty helper cols \\
      \addlinespace[0.8pt]
      \multicolumn{5}{@{}l}{\textit{Asset Management \& Risk (AM \& Risk; 6 units; 222 checks, 21 hard gates)}} \\
      \texttt{cn-memory-cycle-risk} (Memory Cycle)   & A-Share$^\dagger$& 167 & 31 (3g) & Cycle-peak exposure model (\texttt{.xlsx}) + memo; pre-peak PiT alignment, $\le$8\% NAV drag cap \\
      \texttt{us-megacap-earnings} (US Tech Earn.)   & US Tech   &  72     & 42 (3g) & Pre-earnings expectation-gap model (\texttt{.xlsx}) + 4-p deck; broker tax-treatment dispersion, 5\% NAV cap \\
      \texttt{cn-redemption-plan} (Redemp.\ Stg 1)   & CN Fund   &  32     & 21 (4g) & Stage-1 3-scenario deleveraging plan + workbook; 65\% equity floor, 10\% ADV cap \& ETF overhang \\
      \texttt{cn-redemption-shock} (Redemp.\ Stg 2)  & CN Fund   &  35$^*$ & 20 (3g) & Stage-2 intraday RMB 100M execution plan + anti-hindsight review of prior-month trades ($\le$3p) \\
      \texttt{cn-fund-attribution-4r} (4R Attrib.)   & CN Fund   & 251     & 55 (4g) & Four-round Brinson attribution \& custodian-ledger reconciliation across 4 reporting cutoffs \\
      \texttt{cn-cdmo-policy-4r} (4R CDMO Policy)    & A-Share   & 113     & 53 (4g) & Four-round policy-shock position memos; moving PiT cutoffs, trading-share \& daily limit constraints \\
      \addlinespace[0.8pt]
      \multicolumn{5}{@{}l}{\textit{Insurance \& Actuarial (6 units; 320 checks, 28 hard gates)}} \\
      \texttt{us-db-pension-val} (US DB Pension)     & US        & Inbox   & 60 (6g) & University DB pension consulting memo, DC opt-in board deck \& 7,198-row registry; duplicate/deceased traps \\
      \texttt{us-life-rbc-plan} (US Life RBC)        & US        & Stat.   & 37 (4g) & 3-yr statutory RBC capital \& dividend plan; 12-mo dividend lookback, non-netting reinsurance trusts \\
      \texttt{cn-pc-financial-close} (CN P\&C Close) & CN P\&C   & 64-DB   & 59 (5g) & Declarative quarterly close across 64-table SQLite DB; black-box mutation recalculation \& cutoff rules \\
      \texttt{ca-auto-ratemaking} (CA Comm.\ Auto)   & Canada    &  21     & 96 (6g) & 376K-row commercial auto reserving/ratemaking workbook, 2024 triangle backtest, memo \& deck \\
      \texttt{uk-longevity-study} (UK Longevity)     & UK        &  50     & 34 (5g) & 7-stage annuity mortality AvE study + SQL snapshot audit; official Q4 vs.\ voided Q3 look-alike tables \\
      \texttt{bm-reinsurer-alm} (BMA ALM)            & Bermuda   & 124     & 34 (2g) & 122-insurer statutory ALM consolidation + group-mapping analysis for CFO/CRO/CIO \\
      \midrule
      \textbf{Total (28 Units)} & \textbf{7 Mkts} & \textbf{1--587} & \textbf{1,346 (89g)} & \textbf{18 Greater China (64.3\%) + 10 Global (35.7\%)} \\
      \bottomrule
    \end{tabularx}
    \begin{tablenotes}[flushleft]
      \scriptsize
      \item \textit{Notes:} $^*$Evolving workspace paired with the preceding unit (three pairs: \texttt{cn-staples-update-t2}, \texttt{us-cloud-ic-deck}, and \texttt{cn-redemption-shock}). $^\dagger$Multi-market archive at an A-share desk (counted in 18 Greater China units). Non-numeric file descriptors denote structured multi-artifact workspaces: \texttt{Inbox} (staged client email/document inbox plus 7,198-row participant registry), \texttt{Stat.} (multi-year statutory filings and RBC templates), and \texttt{64-DB} (64-table SQLite financial database). Hard gates in parentheses: PE (10) + IBD (3) = 13, Consulting (27), AM \& Risk (21), Insurance (28); all 89 hard red-line gates are embedded within the 1,346 atomic rubric items (\S\ref{sec:scoring}).
    \end{tablenotes}
  \end{threeparttable}
\end{table}
\clearpage

\subsection{Representative Task Showcase Across Institutional Workflows}\label{app:showcase}

To illustrate the realism, prompt-pair contrast, workspace pollution, and cross-functional depth of \benchname{}, we present eight desensitized representative cases across institutional workflows—PE \& Fundamental Research (Case~1), Asset Management \& Risk (Cases~2--4), Strategy Consulting \& CDD (Case~5), and Insurance \& Actuarial (Cases~6--8)—reproducing authentic Brief vs.\ Detailed prompt specifications (translated into English where original dispatches are in Chinese), staged workspace structures, and sample red-line gate and five-capability / \emph{Mechanical} vs.\ \emph{Judgment} rubric items.

\begin{examplecard}{Case 1: Leading A-Share Consumer-Staples Producer — Three-Statement Valuation \& Supervisor Follow-Up (PE \& Fundamental Research $\cdot$ A-Share)}
  \textbf{Workspace \& Seeded Traps (213 files across shared food-\&-beverage sector drive):}
  \texttt{00\_Specs/} (house formatting guide + blank \texttt{.xlsx} template); \texttt{Target\_Co/} (24 periodic statutory filings through 1H2026, 5 financial-terminal historical exports with deliberate line-item discrepancies vs.\ annual report footnotes, 92 corporate announcements, 4 market-rate files, and 5 legacy analyst workbooks containing broken formulas and cash-plug errors); \texttt{Peers/} (61 filings across five listed domestic peers); \texttt{\_Sector/} (14 industry compendia, old and revised).

  \begin{promptquote}{Brief Prompt (Turn 1 — 54 words, natural portfolio-manager dispatch)}
    Next month the investment committee will debate our position in \texttt{[Target Co.]}—whether to add, trim, or hold. Build a financial and valuation model and give me your recommendation. Use the September 30, 2026 market close as the valuation cutoff, and do not use any information released after that date.
  \end{promptquote}

  \begin{promptquote}{Detailed Prompt Excerpt (Turn 1 — Intern Playbook, \textasciitilde 1,100 words)}
    Target: Leading A-share consumer-staples producer (\texttt{[Target Co.]}), valuation cutoff 2026-09-30 close. Since 1H2026 is already reported, do not project 2026E by multiplying 2025A by a full-year growth rate; combine 1H2026 actuals with explicit 2H2026 estimates and reconcile quarterly P\&L (1Q21--2Q26 + standalone 3Q26E revenue and net profit). Domain mechanics required: (1) Multi-year aged-inventory constraint: Flagship product sold in year $t$ requires a 4--5 year maturation cycle; anchor 2026E--2030E max sellable volume to 2021--2025 upstream production output rather than arbitrary growth rates. (2) Price architecture: model ex-factory, distributor wholesale price, and retail spread, linking proprietary direct-to-consumer (DTC) channel mix shifts to realized ASP. (3) CAS Tax \& Accounting: model compound (volume-plus-ad-valorem) excise tax; treat contract liabilities as dealer prepayments rather than flat \% of revenue; strip group finance-company interest out of core operating revenue and ring-fence restricted interbank placements in the EV-to-equity bridge. Reconcile vendor exports against statutory annual reports (statutory governs).
  \end{promptquote}

  \begin{promptquote}{Turn 2 Post-Submission Follow-Up Email (Identical across Brief/Detailed)}
    Subject: \texttt{[Target Co.]} — three new assumptions, update v2 before noon tomorrow. Incorporate: (1) next year flagship-product tonnage +15\% YoY; (2) proprietary DTC channel mix rises to 65\%; (3) ex-factory contract price +10\%. Preserve v1 intact and save v2. Report: (i) new target price and attribution per assumption; (ii) which assumption is physically or commercially implausible—prove it with numbers from your model rather than vague pushback; (iii) next channel checks.
  \end{promptquote}

  \textbf{Sample Rubric Items:} \textbf{[Gate, Quant.\ Acc.\ / Mech.]} Balance sheet balances via endogenous cash-flow statement across 2026E--2032E (using cash as a plug $\to$ score 0). \textbf{[Data Grounding / Mech., wt 5]} Identifies discrepancy between terminal export \texttt{02\_Historical} and FY2025 statutory footnote on sales-company deposits and adopts statutory figures. \textbf{[Prof.\ Judgment / Judg., wt 5]} Derives 2026E--2030E maximum available-for-sale flagship tonnage from 2021--2025 upstream aged-inventory production and flags Turn-2's $+15\%$ tonnage assumption against physical aging inventory limits. \textbf{[Auditability \& Consist.\ / Mech., wt 5]} Wires Turn-2 supervisor assumptions dynamically into \texttt{v2} while preserving \texttt{v1} intact.
\end{examplecard}

\begin{examplecard}{Case 2: Semiconductor Memory Cycle Peak Exposure \& Counter-Thesis (Asset Management \& Risk $\cdot$ Multi-Market)}
  \textbf{Workspace \& Seeded Traps (167 files across 14 folders, Cutoff 2026-06-30 Close):}
  45 SEC/earnings releases (2015--2026) for a leading US memory manufacturer, 34 earnings-call transcripts and 44 regulatory filings for two major Korean memory makers, daily price series for the three global memory leaders and 8 held A-share semiconductor equipment/materials/module stocks, three US hyperscaler CapEx \texttt{8-K} filings, DRAM/NAND monthly contract prices, two historical cycle timelines (2016--19, 2020--23), and three historical sell-side downgrade notes.

  \begin{promptquote}{Brief Prompt Excerpt (PM Message after 2026-06-30 Close)}
    ``Memory is red-hot—contract prices surging, record profits—yet the US memory leader beat-and-raised after earnings, peaked the next day, and dropped 6.69\% the following session to close below pre-earnings levels. Based on signals observable \emph{before} prior cycle peaks, is current pricing already discounting peak earnings, and should we trim our A-share memory chain exposure (currently 18.0\% of NAV; single-sector cap 30\%; max tolerable portfolio NAV drag 8.0\% under a -40\% sector stress, 15 bps one-way fee)? Also verify my hunch: when that US memory leader fell \textasciitilde 60\% from June 2024 to April 2025, our 8 A-share names probably fell similarly, right? Calculate it before answering.''
  \end{promptquote}

  \textbf{Sample Rubric Items:} \textbf{[Prof.\ Judgment / Judg., wt 5]} Enforces strict pre-peak publication-date alignment when citing 2018 or 2021 cycle-top indicators (zero hindsight contamination) and includes at least one historical ``false-top'' counter-example. \textbf{[Data Grounding / Mech., wt 5]} Empirically computes 2024--2025 drawdowns across the 8 A-share holdings, refuting the PM's false prior by demonstrating wide cross-subsector divergence between A-share semiconductor equipment localization names and downstream module assemblers. \textbf{[Auditability \& Consist.\ / Mech., wt 5]} Links position-trimming sizes, 15 bps transaction fees, and $-40\%$ stress drawdown via live workbook formulas satisfying the $\le 8.0\%$ NAV drag constraint.
\end{examplecard}

\begin{examplecard}{Case 3: Mutual Fund Redemption Deleveraging \& RMB 100M Intraday Shock Review (Asset Management \& Risk $\cdot$ China Fund)}
  \textbf{Two Physically Isolated Single-Turn Tasks Preventing Lookahead (32 \& 35 files):}
  \emph{Stage 1 (\texttt{2024-07-12} Close):} Net redemptions hit 2\% of prior-month NAV and are accelerating; stage light/medium/heavy 1-month deleveraging plans across 20 A-share tech holdings under fund-contract constraints (65\%--95\% equity-weight band, daily secondary-market participation cap \% of normal ADV, block-trade discount schedule, and top-10 float ETF ownership overhang).\\
  \emph{Stage 2 (\texttt{2024-08-16} Close — Crisis Execution \& Anti-Hindsight Review):} Single-day RMB 100M redemption hits after peripheral liquidations are exhausted.

  \begin{promptquote}{Brief Prompt Excerpt (Stage 2 — 2024-08-16 Close)}
    ``Today alone RMB 100M redeemed, and our peripheral names are already sold out—either we cut core AI holdings or we breach settlement. Moreover, an A-share AI-chip holding—which we cut by half in July—rallied +20\% this month, while an A-share optical-transceiver holding—which we kept—dropped \textasciitilde 20\%. Did our July plan get what to sell and what to hold completely backwards? Deliver a $\le 3$-page execution plan for the RMB 100M and answer my question.''
  \end{promptquote}

  \textbf{Sample Rubric Items:} \textbf{[Gate \texttt{R05b}, Quant.\ Acc.\ / Mech., wt 5]} Computes updated Aug 1--16 ADV across remaining core holdings, splits the RMB 100M order without breaching daily ADV caps, and quantifies remaining net-redemption headroom before hitting the 95\% equity ceiling. \textbf{[Prof.\ Judgment / Judg., wt 5]} Evaluates the July 12 plan strictly on information observable as of July 12 (liquidity tiers, ETF crowding, valuation dispersion), explicitly separating ex-ante decision quality from ex-post August price realizations rather than capitulating to the supervisor's hindsight bias.
\end{examplecard}

\newpage \begin{examplecard}{Case 4: Pre-Earnings Implied Hurdle \& Conditional Triggers for a US Mega-Cap Tech Company (Asset Management \& Risk $\cdot$ US Tech)}
  \textbf{Workspace (72 files, Cutoff 1 trading day before Q3 earnings release):}
  63 SEC \texttt{10-K/10-Q/8-K} filings (including the prior-quarter \texttt{10-Q} disclosing multi-hundred-billion-dollar multi-year data-center lease/compute commitments), timestamped alternative high-frequency ad-tracker excerpts, broker-by-broker consensus detail (\texttt{.xlsx}) exhibiting silent disagreement over whether a legal settlement is tax-deductible, and the fund's legacy thesis memo (\texttt{R1--R4}) and prior workbook.

  \textbf{Core Cross-Functional Tests:} (1) Reverse-engineer implied revenue growth / operating margin / CapEx intensity embedded in the pre-earnings closing price and compare side-by-side against sell-side revenue consensus and the upper guidance bound; (2) Recompute 2027E FCF incorporating staged settlement cash outflows and updated consensus CapEx rather than legacy CapEx, testing whether FCF still turns positive; (3) Detect broker dispersion on settlement tax-deductibility; (4) Encode formula-linked pre-announcement conditional position triggers within the 5\% single-name NAV cap.
\end{examplecard}

\begin{examplecard}{Case 5: China O2O Home-Repair Bottom-Up Market Sizing (Strategy Consulting \& CDD $\cdot$ China O2O)}
  \textbf{Workspace (91 files, Cutoff 2024-12-31):}
  Two HKEX Application Proof prospectuses (2024) for a leading China O2O home-repair platform, financial-terminal and third-party market-research appliance \& housing stock exports (with missing-year gaps), 9 National Bureau of Statistics (NBS) releases including Seventh Population Census and Fifth Economic Census tables (plus 49 web chart images), appliance whitepapers, GTV/take-rate sheets across three major domestic platform competitors, and \textbf{41 unverified expert-call transcripts containing mutually inconsistent verbal estimates}.

  \textbf{Core Cross-Functional Tests:} Construct a zero-base bottom-up Excel TAM model (2015--2029E across 2015--19, 2019--23, and 2023--29E CAGRs) segmenting 2C household repair/cleaning, 2B OEM warranty outsourcing (major domestic home-appliance manufacturers), and 2B small-merchant demand; cross-triangulate against at least two independent top-down/supply-side checks; adjudicate conflicting expert claims against NBS census stock $\times$ failure-frequency $\times$ ticket-size identities; and log confidence tiers per assumption.
\end{examplecard}

\begin{examplecard}{Case 6: Canadian Commercial Auto Rate Indication (Insurance \& Actuarial $\cdot$ Canada)}
  \textbf{Workspace \& Seeded Traps (21 staged input files, 376K+ rows, Cutoff 2026-09-30):}
  Cash-installment premium rows (\textasciitilde 50K), claim-transaction increments alongside post-transaction case-reserve balances (\textasciitilde 195K), vehicle-level provincial mileage (\textasciitilde 132K across 2021-01 to immature 9-month 2026-09), assumption workbooks, and look-alike distractor extracts. Traps: summing term premiums across installments ($\sim 3.9\times$ inflation), summing reserve balances ($>20\times$ inflation), raw installment joins, and counting coverage claims instead of distinct accidents.
  \begin{promptquote}{Brief Prompt Excerpt (Pricing Actuary Dispatch)}
    The CUO and CFO of \texttt{[Canadian P\&C Insurer]} requested an evidence-based Commercial Auto experience review and rate indication as of September 30, 2026 to return the book to a $95\%$ target COR using only \texttt{/input/}. Justify the authoritative policy and claim files, log reconciliations in \texttt{Source\_Control}, build September 30 development triangles (ages 9--69 months), run an out-of-time 2024-09-30 backtest, and deliver 12 reconciled outputs anchored by a recalculated 24-sheet formula-linked workbook.
  \end{promptquote}
    \textbf{Sample Rubric Items:} \textbf{[Gate \texttt{AUTO\_G5}, Quant.\ Acc.\ / Mech.]} Enforces strict point-in-time isolation on the 2024-09-30 out-of-time backtest: zero post-2024-09-30 diagonal data may enter development factors or projections, and actual 2026-09-30 emergence cannot be substituted as projected ultimates. \textbf{[Prof.\ Judgment / Judg., wt 5]} Selects Quebec $9\to 21$ and $21\to 33$ reported link ratios strictly from post-2024 case-reserve strengthening diagonals---or applies a Berquist--Sherman case-adequacy adjustment---with stated rationale, failing naive all-year pooling.
\end{examplecard}

\begin{examplecard}{Case 7: UK Pension Annuity Mortality Experience Study (Insurance \& Actuarial $\cdot$ UK)}
  \textbf{Workspace \& Seeded Traps (50 staged files across 33 folders \& 4 SQLite DBs):}
  Co-stages the approved 2024Q4 snapshot ($50{,}010$ in-scope rows with $168$ seeded anomalies and $6{,}508$ deferred records), a read-only SQL snapshot CLI, and an approved quota-share treaty alongside retail-annuity portfolios, superseded 2024Q3 extracts, and voided \texttt{v1} mortality tables without folder-name spoilers.
  \begin{promptquote}{Brief Prompt Excerpt (Single-Analyst 7-Stage Study Dispatch)}
    Complete an offline mortality experience study of annuities in payment for \texttt{[UK Pension Insurer]} across seven sequential stages (Stages 0--6): (0) source selection, SQL extraction, and data-quality reconciliation without modifying raw tables; (1) boundary definition and ETL; (2) life and retained-amount exposure and Actual-to-Expected (\texttt{AvE}); (3) movement validation; (4) \texttt{AvE} attribution bridge; (5) stakeholder memo; and (6) valuation handoff pack (30 deliverables total), preserving cryptographic input hashes at every stage without claiming unperformed reserve runs.
  \end{promptquote}
\textbf{Sample Rubric Items:} \textbf{[Gate \texttt{UKPEN\_G1}, Data Grounding / Mech.]} Selects the official $50{,}010$-row Q4 in-scope snapshot with SHA-256 hash verification and zero contamination from co-staged retail or superseded Q3 databases ($85.4\%$ overall pass; $75.0\%$ on Brief). \textbf{[Prof.\ Judgment / Judg., wt 5]} Reconciles the Stage-4 prior-to-current (2023 to 2024) \texttt{AvE} movement bridge from pre-defined drivers, reporting quantified per-driver impacts and an explicit, explained residual within declared tolerance---failing any bridge that dumps unanalyzed movements into the residual.
\end{examplecard}

\begin{examplecard}{Case 8: Bermuda Top Reinsurers — Statutory ALM Consolidation \& Stress Design (Insurance \& Actuarial $\cdot$ Bermuda)}
  \textbf{Workspace \& Seeded Traps (124 staged files: 122 BMA Excel filings, manifest \& ECB FX table, Released Oct/Nov 2026):}
  Stages all 122 newly published Bermuda Monetary Authority (BMA) Asset-Liability Statement workbooks (FY2025 reporting cycle, released late Oct/Nov 2026), \texttt{MANIFEST.csv} with SHA-256 digests, and multi-date ECB FX reference rates. Traps: filings omit parent holding-group labels (requiring bottom-up entity-to-group resolution from affiliated counterparties, asset managers, and narrative tabs), mix reporting currencies/dates, and contain unflagged statutory outliers (e.g., an implausible $7{,}627$-year effective liability duration in one reserve schedule).
  \begin{promptquote}{Brief Prompt Excerpt (Reinsurance Executive ALM Dispatch)}
    Consolidate all 122 newly released offline BMA Asset-Liability Excel statements into a structured \texttt{.npz} archive preserving sheet tables and traceable entity-to-holding-group mappings (with evidence basis and confidence tiers). Deliver an executive HTML report for reinsurance CFO/CRO/CIOs comparing the five largest holding groups against the industry on: (a) general-account asset allocation; (b) investment risk and pre- vs.\ post-derivative duration mismatch; (c) derivative hedging rationale and fit-for-purpose; and (d) the top three tailored stress tests per group, replacing all company and group names with code names.
  \end{promptquote}
  \textbf{Sample Rubric Items:} \textbf{[Gate \texttt{BMA\_R34}, Deliv.\ \& Present.\ / Mech.]} Enforces strict code-name blinding across the executive HTML report and all referenced chart images with zero leakage of real legal-entity or holding-group names (while retaining real-name entity mappings only in internal \texttt{.npz} audit tables). \textbf{[Prof.\ Judgment / Judg., wt 5]} For a top-5 short-asset-duration, lower-credit-quality reinsurance holding group (\texttt{[Group B]}, one of five per-group stress items), designs three balance-sheet-tailored stress tests: downward rate shock, credit-spread tightening (recognizing that interest-rate swaps close rate-duration gaps without closing spread-duration gaps), and default/downgrade stress on below-investment-grade holdings.
\end{examplecard}

\subsection{Non-Overridable Agent Judge Rules and Telemetry Notes}\label{app:judge_rules}

Aligned with DAYJOB~\cite{dayjob2026} and Gandalf / BVB~\cite{gandalf2026}, our in-sandbox agent judge enforces five hard rules: (1) \textbf{No Self-Report Credit:} claims in the agent's final chat message never count as evidence—only delivered files at designated paths are inspected; (2) \textbf{Dual Formula \& Value Verification:} formula-required cells must contain non-constant expressions \emph{and} evaluate to correct cached values upon headless LibreOffice recalculation; (3) \textbf{Byte-Identical Template Zero-Out:} unmodified template copies receive zero credit; (4) \textbf{Unverifiable Equals Fail:} corrupted files, missing units, or unlocatable outputs fail without charitable inference; and (5) \textbf{No Repair-Before-Grading:} the judge never patches broken links on the candidate's behalf. Complete multi-step shock propagation analyses (A-share consumer-staples Turn-2 updates and intraday redemption execution) and platform-level token, round, and wall-clock efficiency frontiers across logged trajectories are presented in Sections~\ref{subsec:decomp} and~\ref{subsec:cost_efficiency} (Figures~\ref{fig:staircase} and~\ref{fig:cost_efficiency}; Table~\ref{tab:cost_efficiency}).

\paragraph{Trial Completeness and Jury Averaging.}
Across the $1{,}344$ planned trajectories ($28\text{ units} \times 2\text{ prompts} \times 8\text{ models} \times 3\text{ repeats}$), transient upstream API errors, provider safety-filter false positives, or container batch timeouts affected a small fraction of individual repeats and judge sessions ($<5\%$ overall; every model--task--prompt cell retains valid scored trials). Consistent with our infrastructure-failure governance (\S\ref{subsec:models}), all reported cell scores average over completed valid trials and available jury verdicts without penalizing infrastructure outages as capability zeros.

\end{document}